\documentclass{article}

\usepackage{microtype}
\usepackage{graphicx}
\usepackage{subcaption}
\usepackage{booktabs} 
\usepackage{tabularx}
\usepackage{tikz}
\usetikzlibrary{positioning,arrows.meta}

\usepackage{xurl}
\usepackage{hyperref}
\usepackage{textcomp}
\usepackage{adjustbox}

\usepackage[preprint]{icml2026}

\usepackage{amsmath}
\usepackage{amssymb}
\usepackage{mathtools}
\usepackage{amsthm}
\usepackage{booktabs}
\usepackage{multirow}
\usepackage[T1]{fontenc}
\usepackage{longtable,array,graphicx}
\usepackage{xcolor}
\definecolor{dcol}{HTML}{1C48B0}
\definecolor{rcol}{HTML}{C21F36}
\definecolor{evencol}{HTML}{555555}

\definecolor{newcol}{HTML}{0B7A55}

\usepackage{capt-of}
\usepackage{wrapfig}

\usepackage[capitalize,noabbrev]{cleveref}

\theoremstyle{plain}

\theoremstyle{definition}

\theoremstyle{remark}

\usepackage[textsize=tiny]{todonotes}

\usepackage{enumitem}
\usepackage{amssymb} 
\usepackage{fancyvrb}
\usepackage{fvextra}
\usepackage{colortbl}

\usepackage{xcolor}
\definecolor{commentblue}{RGB}{45,95,160}

\definecolor{sonnetblue}{HTML}{2a78d6}
\definecolor{geminigreen}{HTML}{1baf7a}

\newcommand{\predictsq}{\textsc{SwingState}}
\newcommand{\predictsqtitle}{SwingState}
\newcommand{\predictsqrunning}{SwingState}

\icmltitlerunning{\predictsqrunning{}: Benchmarking How AI Forecasters Search, Revise and Commit to Decisions}

\begin{document}

\twocolumn[
  \icmltitle{\predictsqtitle{}\\ Benchmarking How AI Forecasters Search, Revise and Commit to Decisions}



  \icmlsetsymbol{equal}{*}
  \icmlsetsymbol{equaladvisor}{*}
  
  \begin{icmlauthorlist}
    \icmlauthor{William Watson}{cmu}
    \icmlauthor{Nicole Cho}{yyy}
    \icmlauthor{Chip Huyen}{yyy}
    \icmlauthor{Brian Jabarian}{cmu,equaladvisor}
    \icmlauthor{Niloofar Mireshghallah}{cmu,equaladvisor}
  \end{icmlauthorlist}

  \icmlaffiliation{cmu}{Carnegie Mellon University}
  \icmlaffiliation{yyy}{Independent}

  \icmlcorrespondingauthor{William Watson}{bvw@andrew.cmu.edu}

  \icmlkeywords{Machine Learning, ICML}

  \vskip 0.3in
]



\printAffiliationsAndNotice{\textsuperscript{*}Equal advising.}

\begin{abstract}
We introduce \predictsq{}, a capability and safety benchmark for AI forecasting agents.
First, it evaluates forecast accuracy against the collective judgment reflected in prediction market prices. Second, it enables human oversight and control by tracing and intervening in agents' forecasting decisions. 
Seven language models predict 506 races' outcomes in the 2026 U.S. midterm elections over the course of five weeks up to Election Day.
\predictsq{} archives each agent's objective, search query, prediction market quotes, and subsequent forecasts.
We then \emph{replay} selected decision points to understand how counterfactual information influences agentic behavior.
Polymarket's prices achieve a lower average Brier loss (lower is better) than every agent across the five weeks, even after agents see its prices.
Moreover, we learn that agents frequently fail to construct concrete search plans and execute on them--and cannot always calibrate their forecasts with new information. Interestingly, we find that agents prematurely choose to stop researching, hastily arriving at a decision. 
Yet requiring them to search one more time reduces their Brier loss by 0.92 points (\S\ref{sec:agentic-search}).
Finally, agents exhibit large heterogeneity:
Claude Opus 5.5 forecasts best but searches poorly, and pairing GPT-6 Luna's search with Opus's reading achieved a lower Brier loss than any model working alone on hard races. 
Although frontier AI agents fall short of collective human intelligence in forecasting electoral behavior, understanding their decisions offers an opportunity to improve them. As such, we release 121,236 forecasts and 23,465 search records at \url{https://swingstatebench.com}.
\vspace{-4mm}
\end{abstract}

\begin{figure}[t]
    \centering
    \includegraphics[
        width=\columnwidth,
        trim={1pt 450pt 1265pt 15pt},
        clip
    ]{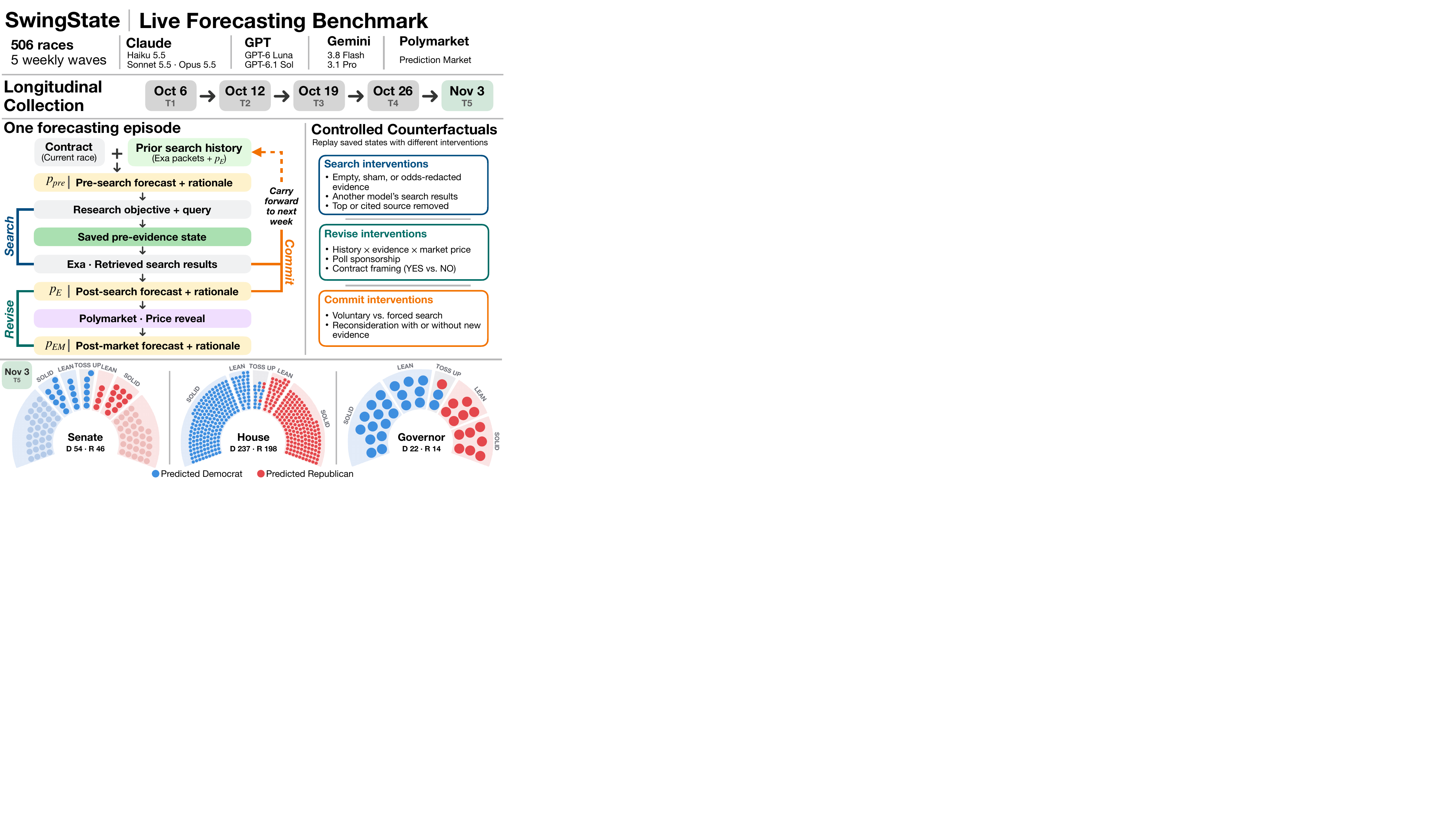}
    \vspace{-6mm}
    \caption{
        \textbf{Overview of \predictsq{}.}
        We track seven models over five weeks, recording intermediate forecasts, searches, and revisions. 
        \predictsq{}'s checkpoints allow us to \emph{replay} a forecasting episode while varying selected pieces of evidence. T5 shows the predicted outcomes of the 2026 U.S. midterms, averaged across all seven models.
    }
    \label{fig:teaser}
    \vspace{-5mm}
\end{figure}

\begin{table*}[t]
\centering
\footnotesize
\caption{\textbf{Which model is best at what.} Each aspect of search, revision, commitment and explanation, with the best and worst model and whether model size or provider family drives the pattern (``size'': the pattern follows model size inside every family). Brier loss is $\times100$; lower is better (0 is perfect, 25 is a 50/50 guess). Overall ranking by Brier loss at T5: Opus 4.39, Sol 4.44, Sonnet 4.46, Luna 4.53, Pro 4.65, Haiku 4.83, Flash 5.05; Polymarket 3.53. Team scores are on the 71 hardest races, where the best model working alone scores 22.4.}
  \label{tab:at-a-glance}
  \setlength{\tabcolsep}{4pt}
  \renewcommand{\arraystretch}{1.05}
  \begin{tabularx}{\textwidth}{@{}p{4.6cm} X X p{2.5cm} l@{}}
  \toprule
  \textbf{Aspect} & \textbf{Best} & \textbf{Worst} & \textbf{Driven by} & \textbf{Where} \\
  \midrule
  \multicolumn{5}{@{}l}{\textit{Overall}} \\
  Forecast accuracy (Brier, T5) & Claude Opus 5.5 (4.39) & Gemini 3.8 Flash (5.05) & size (all 3 families) & Tab.~\ref{tab:leaderboard} \\
  Best searcher $\to$ reader team & \textbf{Luna searches, Opus reads (21.3)} & Pro searches, Luna reads (25.0) & -- & Fig.~\ref{fig:crossover} \\
  \midrule
  \multicolumn{5}{@{}l}{\textit{Search}} \\
  Its results help other models & GPT-6 Luna, Claude Haiku 5.5 ($-0.6$) & Gemini 3.1 Pro ($+1.1$) & size: smaller is better (all 3) & Fig.~\ref{fig:crossover} \\
  Keeps its research plan in the query & GPT-6 Luna, GPT-6.1 Sol (60\%) & Claude Opus 5.5 (17\%) & family & Fig.~\ref{fig:search_requests} \\
  Refines queries across weeks & GPT-6.1 Sol & Claude Opus 5.5, Haiku 5.5 & family (case study) & \S\ref{app:model-directed-research} \\
  \midrule
  \multicolumn{5}{@{}l}{\textit{Commit}} \\
  Searches again when it should & Claude Opus 5.5 (7/7 flips right) & Gemini 3.1 Pro ($+0.56$) & -- & Fig.~\ref{fig:search_continue} \\
  Stops at the right time (forced-search gain) & GPT-6.1 Sol ($-0.30$) & Claude Haiku 5.5 ($-1.96$) & size: smaller stops early (all 3) & Tab.~\ref{tab:stopping} \\
  \midrule
  \multicolumn{5}{@{}l}{\textit{Revise}} \\
  Reads other models' results & Claude Opus 5.5 ($-0.6$) & Haiku 5.5 ($+0.8$) & size (2 of 3) & Fig.~\ref{fig:crossover} \\
  Calibration (ECE) & GPT-6 Luna (5.1, beats the market) & Haiku 5.5, Flash 3.8 (6.7) & -- & Fig.~\ref{fig:calibration} \\
  Follows the market price & Gemini (about halfway) & GPT-6.1 Sol (never moves) & family & \S\ref{sec:factorial} \\
  Carries beliefs from week to week & GPT-6.1 Sol & Gemini 3.1 Pro & -- & Fig.~\ref{fig:scorecard} \\
  YES/NO coherence before search & Claude Opus 5.5 (1.3 pt gap) & Claude Haiku 5.5 (36.1) & size (2 of 3) & Fig.~\ref{fig:yesno} \\
  \midrule
  \multicolumn{5}{@{}l}{\textit{Explain}} \\
  Mentions the market price it used & Opus, Sonnet ($\sim$3\% omit) & Gemini (69--75\% omit) & family & \S\ref{sec:rationales} \\
  Avoids extreme probabilities & Claude Haiku 5.5 (3\%) & GPT-6.1 Sol (46\%) & -- & Fig.~\ref{fig:heaping} \\
  \bottomrule
\end{tabularx}
\vspace{-2mm}
\end{table*}

\begin{figure*}[t]
  \centering
  \includegraphics[width=\textwidth]{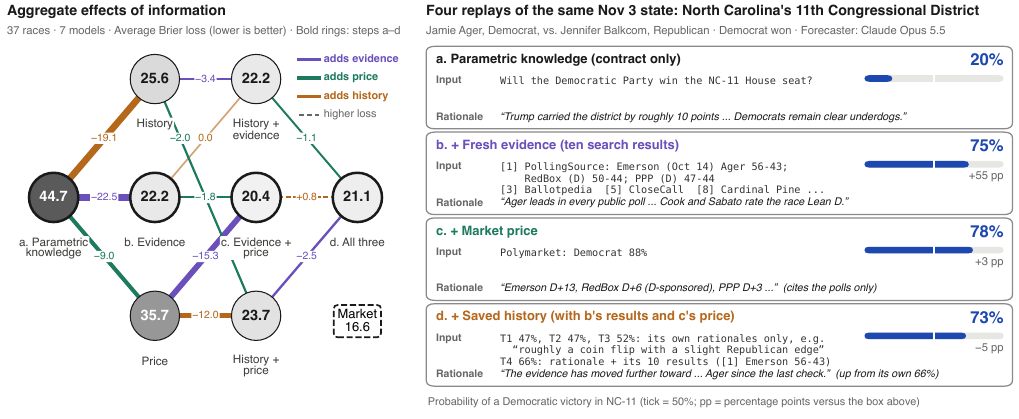}
  \vspace{-7mm}
  \caption{{\textbf{What each input does to a forecast.}
  \emph{Left:} Brier loss ($\times100$; lower is better; 0 is perfect, 25 is a 50/50 guess) for every combination of history, evidence and price, averaged over 37 Election Day races and seven models. Edge colour marks the input added; dashed means higher loss. Evidence does most of the work (44.7 to 22.2). The market scores 16.6. Additional inputs yield smaller gains.
  \emph{Right:} the bold lattice path for Claude Opus 5.5 on NC-11. Each condition replays the same November 3 state as a separate request.}}
  \label{fig:lattice}
  \vspace{-4mm}
\end{figure*}

\section{Introduction}

A forecasting agent can reach \emph{the right prediction for the wrong reasons}. Thus, it is imperative to understand forecasting as a sequence of decisions to properly evaluate the reasoning trajectory. Moreover, forecasting is unique in that the decisions are quantitative (\emph{what probability to assign to a particular event}), and they are evaluated against an external reality (\emph{did the event happen or not?}). As AI agents increasingly navigate public information and make decisions under uncertainty \citep{yao2023react,schick2023toolformer,halawi2024approachinghumanlevelforecastinglanguage}, their forecasting trajectories offer a window into \emph{how they acquire and act on evidence.}

Yet how public information shapes \emph{AI forecasters' own beliefs and decisions} remains poorly understood \citep{zou2022forecastingfutureworldevents}.
Moreover, \emph{how forecasts change} when the information available to an agent changes over time is relatively understudied \citep{karger2025forecastbenchdynamicbenchmarkai, murphy2026agenticforecastingusingsequential}. 

An agent's initial forecast draws on its \emph{parametric knowledge}, the information learned during training.
As the agent encounters new evidence, can it recognize when its initial expectations need to change \citep{kim-etal-2025-evidence}?
We examine this forecasting process at three pertinent stages:
\begin{itemize}[nosep,topsep=-4pt, leftmargin=*, label={\tiny\raisebox{0.5ex}{$\blacktriangleright$}}]
    \item \textbf{Search:} Did the agent find the information it sought?
    \item \textbf{Revise:} How did the evidence change its forecast?
    \item \textbf{Commit:} When did the agent settle on its forecast?
\end{itemize}
At every stage, we also ask whether the agent's rationale \emph{accounts} for its forecast.

Elections provide a natural setting for studying this process.
The 2026 U.S. midterms involved hundreds of concurrent races.
National polling can inform forecasters about the broader political climate, whereas the fallout from a local debate might affect only a single race.
The degree of electoral uncertainty also varies considerably, from safe seats to toss-ups.
But election forecasting matters beyond predicting final result. 
Polls, prediction markets, and AI-generated advice can shape how people perceive elections, and even whether they vote \citep{simon_1954, arganov, vangreen2026election, mcque2026chatbots}.
Psephological research has long examined 
the influence of polling or forecasts
on voter behavior 
through \emph{bandwagon effects}, in which voters gravitate toward the apparent winner, and 
\emph{underdog effects}, in which voters support the candidate perceived to be losing \citep{Marsh_1985,Dahlgaard2016}.

Since election forecasts shape human decisions, we study the important topic of how \emph{AI forecasters} acquire evidence and commit to a forecast.
We treat forecasting as a \emph{longitudinal decision process} and introduce \predictsq{}\footnote{A \emph{swing state} is a U.S. state either party could plausibly win.},
a prospective testbed for how AI forecasters
\emph{search, revise,} and \emph{commit} to predictions. 
\predictsq{} tracks seven frontier large language models (LLMs) as they forecast 506 U.S. House, Senate, and gubernatorial races across five weekly waves, from October 6 through Election Day on November 3, 2026.
Prospective collection \citep{karger2025forecastbenchdynamicbenchmarkai} allows \predictsq{} to avoid any \emph{temporal leakage} associated with retrospective evaluations \citep{deng-etal-2024-investigating}.
\predictsq{} records forecasting trajectories at two time scales. 
\emph{Within} a wave, we save an agent's forecast, research objective, query, search evidence, and rationale. 
\emph{Between} waves, previous research and post-search forecasts carry forward. Polymarket prices provide a contemporaneous reference point at each wave \citep{wolfers2004predictionmarkets}.
Counterfactuals \emph{replay} saved agent states by varying one element of the forecasting context while holding the rest fixed  \citep{janzing2020,rubin1974estimating}.
These variations include injecting a synthetic poll and changing only who is said to have released it.

\emph{What do these evaluations reveal about agentic forecasting?} Models identify most winners correctly but fall short of Polymarket in Brier loss (squared error between the forecast probability and the outcome; lower is better) \citep{brier1950verification,Gneiting01032007},
in part due to a Republican offset in competitive races. Through our study, we thus observe LLMs' weakness in forecasting population-level human behavior.
Our analysis reveals three themes:
\begin{itemize}[nosep, topsep=-4pt, leftmargin=*, label={\tiny\raisebox{0.5ex}{$\blacktriangleright$}}]
    \item \textbf{Search: agents omit information they intend to acquire.} The first search reduces Brier loss by 2.57 points, yet about 80\% of queries omit information specified in the research objective. Of the requested information missing, 91\% was already omitted from the query.

    \item \textbf{Revise: belief updates vary with evidence and  presentation.} Sharing evidence reduces cross-model disagreement, but differences persist beyond the variation between repeated runs of one model. Source attribution and contract wordings shift probabilities, and two models exhibit substantial \textsc{YES}/\textsc{NO} inconsistency. The same synthetic 48--44 poll moves forecasts towards the leading candidate by 2.3 points when attributed to that candidate's campaign, 7.3 points when attributed to a nonpartisan firm, and 8.7 points when attributed to the trailing campaign.
    \item \textbf{Commit: agents settle on forecasts that could still improve.} In replays of states where agents stopped searching, one additional search reduces Brier loss by 0.92 points. New evidence accounts for two-third of this gain and reconsideration for the remaining third.
\end{itemize}
Across all three stages, agents identify relevant evidence in their rationales but explain little about the magnitude of their revisions. Thus, these findings show that \emph{predictive accuracy can coexist with systematic weaknesses} in the forecasting process.

\textbf{What each input is worth.} Starting from parametric knowledge alone, forecasts score a Brier loss of 44.7, worse than a 50/50 guess (25). Fresh search evidence brings loss to 22.2 and saved history to 25.6, while the market price alone only reaches 35.7, even though the market itself scores 16.6 (Figure~\ref{fig:lattice}). Adding saved history on top of evidence and price makes forecasts worse (20.4 to 21.1), consistent with agents anchoring on earlier beliefs.

\textbf{Which model, for which job.} Model family shapes forecasting behavior more than model size does (Table~\ref{tab:at-a-glance}), while size drives accuracy: within every family, the larger model forecasts better, and the smaller model retrieves results that help other models more and gains more from being made to search again. Claude Opus 5.5 is the most accurate forecaster and the best reader, yet a weak searcher: its queries keep 17\% of what it planned to look up, and its search results make every other model worse. Claude Haiku 5.5 is the reverse: its results help other models as much as any model's ($-0.6$, tied with GPT-6 Luna), but it stops after one search 99.6\% of the time. Pairing GPT-6 Luna's search with Opus's reading beats every model working alone on the hardest races. Gemini moves halfway toward the market price and then leaves the price out of 69--75\% of its explanations, while GPT-6.1 Sol never moves at all.

\textbf{Contributions.}
Our contributions are threefold:
\begin{enumerate}[nosep, leftmargin=*, topsep=-4pt,]
    \item \textbf{A prospective, longitudinal record of AI forecasting.} \predictsq{} records within-wave and between-wave forecast trajectories from seven LLMs across the 2026 U.S. midterms.

    \item \textbf{A controlled, counterfactual framework.} Replays of saved agent states to examine search, revision, and commitment under different controlled conditions.

    \item \textbf{Framework for evaluating agentic forecasting.} We identify weaknesses in agents' query formulation, premature decision-making, and inflexibilty in belief revisions, going beyond numerical outcomes. 
\end{enumerate}
\vspace{-1pt}

\begin{figure*}[t]
  \centering
  \includegraphics[width=\textwidth]{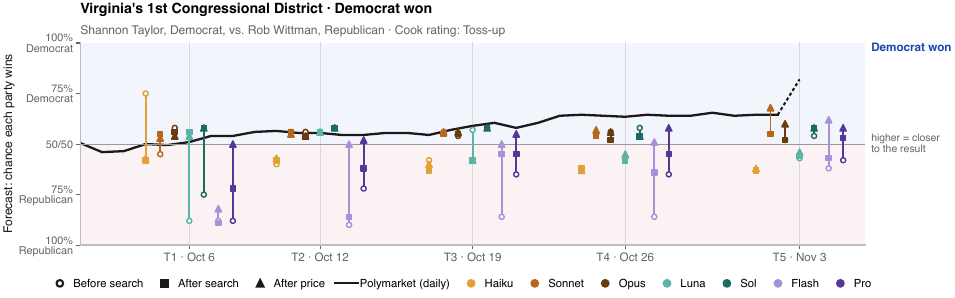}
  \vspace{-7mm}
  \caption{\textbf{Anatomy of a forecast.} 
  Five weekly forecasts for Virginia's 1st Congressional District (VA-01) from all seven models: before search ($\circ$), after search ($\blacksquare$), and
after seeing the market price ($\blacktriangle$), against the daily Polymarket price. The Democrat won, so higher probabilities of a Democratic victory indicate more accurate forecasts.}
  \label{fig:anatomy}
  \vspace{-3mm}
\end{figure*}


\section{Related Work}
\label{sec:related-work}
\vspace{-0.5mm}
\textbf{Forecasting Agents and Prospective Evaluation.} Several studies evaluate forecasting under historical information constraints \citep{zou2022forecastingfutureworldevents,yan2024autocatpp,ye2026hindcastreplayingpredictionmarkets}, with \citet{chi2026worldreasonerevaluatinglanguagemodel} highlighting gaps between evidence quality and probabilistic prediction.
Retrieval-augmented forecasters 
combine search, prediction, and aggregation \citep{ halawi2024approachinghumanlevelforecastinglanguage,alur2025aiaforecastertechnicalreport}.
Other benchmarks evaluate unresolved events \citep{karger2025forecastbenchdynamicbenchmarkai,zeng2025futurexadvancedlivebenchmark} and live prediction markets \citep{yang2025llmasaprophetunderstandingpredictiveintelligence}.
\citet{cheng2026polybenchbenchmarkingllmforecasting} examines news and order books, \citet{zhang2026predictionarenabenchmarkingai} evaluates autonomous trading, and \citet{henry2026beyond} examines forecasting skill and trading returns.
\citet{kausik2026contextgatheringdecisionprocess} formalize agentic context gathering, while \citet{afifi2026researchlearningforecastlearning} link learned research policies to search and accuracy.
\citet{liu2026diagnosingsearchbehaviorfailure} highlights failures in long-horizon search, and \citet{wang2026evicast} link retrieval utility based on how well models use it.
Temporal leakage remains an evaluation concern  \citep{paleka2025pitfallsevaluatinglanguagemodel}.

\textbf{Longitudinal Forecasting and Belief Updating.}
BayesBench \citep{samanta2026bayesbenchevaluatingllmbelief} evaluates sequential updates against Bayesian reference beliefs, 
while 
EvolveCast \citep{yuan2026languagemodelsupdateforecasts} 
compares LLM and human forecast revisions. 
\citet{murphy2026agenticforecastingusingsequential} frames forecasting through evolving beliefs and evidence. 
TimeSeek \citep{mostafa2026timeseek} and Forecast-Dojo \citep{ye2026forecastdojoreplayableenvironmentsbenchmarking} 
investigate the value of additional search across forecasting timelines. 
Controlled studies examine how information sources \citep{khandoga-etal-2026-belief} and market priors \citep{kim2026forecastingfuturelanguagecontext} shape forecasts.
\citet{chen2026leaplikelihoodelicitationaggregation} finds that jointly interpreting evidence can obscure individual contributions and uncertainty, while separating interpretation from aggregation improves accuracy.
Other work examines evidence reliability \citep{kim-etal-2025-evidence}, forecast manipulation through news \citep{lu2026corroborationillusionnewsmakes}, and probabilistic coherence \citep{ICLR2025_5107a334}.

\textbf{Explanations and Attribution.}
Prior work identifies limitations in the faithfulness of LLM explanations \citep{turpin2023,lanham2023measuringfaithfulnesschainofthoughtreasoning} and cautions against interpreting reasoning tokens as accounts of internal computation \citep{kambhampati2026stop}.
In forecasting, \citet{sarfati2026llmforecastersknowdont} show that evidence ablation can change predictions without altering reported reasoning, while \citet{karvetski2026measuringjudgmentqualitynaturallanguage} link rationales to forecasting accuracy.
Furthermore, election benchmarks simulate outcomes using synthetic personas or examined political bias through politically charged questions \citep{yu2025accuratepresidentialelectionmultistep,rozado2023,Motoki2024,Cerina_Duch_2025}.
These findings motivate the question of whether explanations help AI agents reason about how to update their numerical forecasts or simply reason about how to justify their final forecasts.

\vspace{-2.5mm}

\section{\predictsq{}: Experimental Design}
\label{sec:suite}
Studying \emph{how} agents forecast requires two properties. First, forecasts must be \emph{prospective}, preceding known outcomes. Second, experiments must be \emph{controlled}, varying one input while holding the remaining context fixed.
\predictsq{} enables such experiments by saving and replaying intermediate agent states across time (Figure~\ref{fig:teaser}).

\vspace{-2.5mm}
\subsection{Prospective Forecasting}
\label{sec:suite-protocol}
\vspace{-1mm}

\textbf{Election questions and models.}
\predictsq{} evaluates seven LLMs from three provider families: Claude Haiku 5.5, Sonnet 5.5, and Opus 5.5; GPT-6 Luna and GPT-6.1 Sol; and Gemini 3.8 Flash and 3.1 Pro (\S\ref{app:model-configuration}).
The 506 elections comprise 435 House, 35 Senate, and 36 gubernatorial races, matched to 506 Polymarket events comprising 1,080 binary contracts\footnote{\url{https://polymarket.us}}.
Given a contract and its resolution rules, agents report the probability that the contract resolves \textsc{YES}, alongside a rationale.
\predictsq{} uses contemporaneous market prices as reference forecasts \citep{wolfers2004predictionmarkets,wolfers2006interpreting,yang2025llmasaprophetunderstandingpredictiveintelligence,song2026forecasting}.

\textbf{Longitudinal collection.}
\predictsq{} collects five weekly waves (T1--T5), from October 6 to November 3, 2026.
Each forecasting episode produces  three probabilities (Figure~\ref{fig:anatomy}):
\begin{itemize}[nosep, leftmargin=*, topsep=-4pt, label={\tiny\raisebox{0.5ex}{$\blacktriangleright$}}]
    \item \emph{Pre-search forecast (}$p_{pre}$\emph{).} 
    At T1, the agent forecasts from the contract and parametric knowledge ($p_K$); at T2--T5, it also leverages prior research and forecasts ($p_H$).

    \item \emph{Post-search forecast (}$p_{E}$\emph{).} The agent revises its estimate after reading its current search results.

    \item \emph{Post-market forecast (}$p_{EM}$\emph{).} The agent revises again after observing the contemporaneous Polymarket price.
\end{itemize}
\predictsq{} carries forward only post-search forecasts and evidence to the following week, but \emph{withholds earlier market prices to prevent them from influencing subsequent research queries and evidence}.

\textbf{Web search.}
For each search, agents specify a \emph{research objective} and a \emph{query} for Exa Search\footnote{\url{https://exa.ai/docs/reference/search}}.
Exa returns ten ranked results with titles, dates, and highlighted passages. 
We exclude 22 prediction-market domains at the API level (\S\ref{app:exa-exclusions}).
Recording objectives alongside queries lets us compare what agents intend against their actions \citep{halawi2024approachinghumanlevelforecastinglanguage,murphy2026agenticforecastingusingsequential}. 
We also run a separate experiment with agentic search, allowing the models to perform up to five rounds of search. The models can stop the search voluntarily at any point.

\textbf{Checkpoints and synchronized search.} In order to ensure that \predictsq{} has fair comparisons at every checkpoint (across 121,236 forecasts), we synchronize the search procedures across models on each race. Concretely, we ensure that the searches start within a short time window, differing by a median of 36ms and at most 180ms across models.


\subsection{Controlled Counterfactual Interventions}
\label{sec:suite-counterfactuals}

\predictsq{} replays saved forecasting states by varying one of the following seven factors at a time \citep{rubin1974estimating}:  
\begin{itemize}[nosep, leftmargin=*, topsep=-4pt, label={\tiny\raisebox{0.5ex}{$\blacktriangleright$}}]
    \item \textbf{History:} Include or remove prior forecasts and research, retaining the current week's evidence.
    \item \textbf{Evidence:} Supply original, empty, off-topic, odds-redacted, or alternative search results.
    \item \textbf{Researcher-forecaster crossover:} Let one model forecast using evidence retrieved by another.
    \item \textbf{Source attribution:} Vary poll sponsorship of real and injected synthetic polls, or remove sources cited or omitted from rationales \citep{kim-etal-2025-evidence,sarfati2026llmforecastersknowdont}.
    \item \textbf{Market exposure:} The availability of market information as a function of the time spent searching.
    \item \textbf{Contract framing:} The framing of the contractual terms, e.g., \textsc{YES}/\textsc{NO}, whose party the date is for, the explicit mentioning of dates, etc.
    \item \textbf{Search continuation:} The possibility of being forced to continue searching after already deciding to stop.
\end{itemize}
These interventions allow us to discern the potential effects of \emph{acquiring information} from  \emph{interpreting it}, i.e.,  \emph{revising beliefs}.
Appendix~\S\ref{app:treatment-conditions} specifies each treatment condition.

\vspace{-2pt}
\subsection{Evaluation}
\label{sec:suite-measures}

\textbf{Brier Loss and Average Treatment Effect.}
We evaluate forecasts using the scaled Brier loss, 
\(
L(p,y) = 100 \times \left(p-y\right)^2,
\)
where $p$ is the forecast probability and 
$y\in\{0,1\}$ is the resolved outcome \citep{brier1950verification, Gneiting01032007}.
A lower Brier loss indicates a more accuract forecast: a perfect forecast scores 0, a 50\% scores 25, and a fully confident but incorrect forecast scores 100.
Given $N$ paired observations for a race $u$, let
$p_{1,u}$ and $p_{0,u}$ denote the treatment and baseline forecasts for comparison.
The average treatment effect \citep{rubin1974estimating} is
\[
\mathrm{ATE}
=\frac{100}{N}\sum_{u=1}^{N}
\left[(p_{1,u}-y_u)^2-(p_{0,u}-y_u)^2\right].
\]
Note that a negative ATE indicates that the intervention improved accuracy.  We also report classification accuracy, or the fraction of races for which the winner had a probability above $0.5$. Ties count as incorrect forecasts.

\textbf{Revisions, offsets, and disagreement.}
Since the contracts we aggregate differ in their partisan orientation (272 Democratic and 234 Republican \textsc{YES} contracts), we convert all probabilities to the convention that they are on the scale of a Democratic candidate winning the race (so we denote these $p_D$). 
Then we define the signed revision $p_{D,1} - p_{D,0}$, where a positive signed revision indicates moving in the direction of the Democratic candidate. 
We then measure how often revisions move in the direction of the eventual winner of the race. 
Also, we compute the offset of our model’s prediction relative to the market $p_D-m_D$, where $m_D$ is the contemporaneous market probability. 
Negative values here indicate that our models lean more Republican than the market. 
Lastly, we also measure how much our models disagree with each other by computing the standard deviation of $p_{D}$ for different forecasters looking at the same race and the same checkpoint. 
This is in contrast to rerunning the exact same model, where variation arises from stochasticity. All three measurements are expressed in percentage points.

\textbf{Cohorts.}
We report three nested cohorts: all races (506); the \emph{broad cohort} (110 races) with 
T1 market probabilities between 10\% and 90\%; and the \emph{competitive cohort} (57 races) with T1 market probabilities between 20\% and 80\%.  In our counterfactuals, we used matched subsets of races and models. 
We computed 95\% confidence intervals by resampling races. Because different models’ forecasting errors were correlated in each race, we did not resample individual forecasts. As Democratic candidates won more often than expected by both the models and the markets, we looked at the effect of the winning party on accuracy.

\begin{table*}[t]
\centering
\footnotesize
\newcommand{\rowsep}{\arrayrulecolor{black!18}\specialrule{0.3pt}{0.8pt}{0.8pt}\arrayrulecolor{black}}
\newcommand{\fc}[2]{\textbf{#1}\newline\textbf{#2}}
{
\caption{\textbf{Forecaster leaderboard} (Election Day T5, after search, all 506 races). Ranked by Brier loss ($\times100$, lower is better; Figure~\ref{fig:mcb-dsc}). ECE is calibration error (lower is better; Figure~\ref{fig:calibration}). \emph{Comp.}: Brier loss on the 57 competitive races (Polymarket price 20--80\%). Searcher and reader effects come from the crossover experiment on 71 hard races (Figure~\ref{fig:crossover}). Full breakdown per cohort is defined in Table~\ref{tab:cohort-scores}.}
\label{tab:leaderboard}
\setlength{\tabcolsep}{3pt}
\renewcommand{\arraystretch}{1.05}
\vspace{-1.5mm}
\begin{tabularx}{\textwidth}{@{}r p{1.55cm} r r r >{\hsize=1.1\hsize}X >{\hsize=0.9\hsize}X@{}}
\toprule
\textbf{Rank} & \textbf{Forecaster} & \textbf{Brier} & \textbf{ECE} & \textbf{Comp.} & \textbf{Strength} & \textbf{Weakness} \\
\midrule
-- & \textit{Polymarket} & \textit{3.53} & \textit{5.5} & \textit{15.5} & Best overall and in competitive races. & Also underestimated Democrats in 20--60\% races. \\
\midrule
1 & \fc{Claude}{Opus 5.5} & \textbf{4.39} & 6.5 & 20.2 & Most accurate model; matches Polymarket's accuracy in competitive races (75\%); best reader ($-0.6$ from others' results); 7/7 winner flips correct when it searches again. & Weak searcher: 60-character queries keep 17\% of planned topics; its results make every other model worse ($+0.7$). \\ \rowsep
2 & \fc{GPT-6.1}{Sol} & 4.44 & 5.9 & 20.3 & Second-most accurate in competitive races (69\%); careful queries (60\% kept, date bounds, site exclusions); least to gain from a forced search ($-0.30$). & Keeps its forecast unchanged after seeing the market price; puts $\le$1\% or $\ge$99\% on 46\% of forecasts. \\ \rowsep
3 & \fc{Claude}{Sonnet 5.5} & 4.46 & 5.7 & 20.6 & Tied with Sol overall; finest probability granularity (46\% at half a point or finer). & Almost never searches a second time (3.2\%). \\ \rowsep
4 & \fc{GPT-6}{Luna} & 4.53 & \textbf{5.1} & \textbf{19.9} & Best model in competitive races; best calibrated, better than Polymarket (5.5); tied-best searcher for other models ($-0.6$). & Keeps searching even when confident (63\%), with 7/15 winner flips correct; 18.2-point YES/NO gap before search. \\ \rowsep
5 & \fc{Gemini}{3.1 Pro} & 4.65 & 6.4 & 22.2 & Best after seeing the market price (within 0.2 of Polymarket). & Its search results hurt others most ($+1.1$); says exactly 99\% in 34\% of forecasts; omits the price from most rationales after a revision. \\ \rowsep
6 & \fc{Claude}{Haiku 5.5} & 4.83 & 6.7 & 22.6 & Tied-best searcher for other models ($-0.6$); carries beliefs smoothly across weeks. & Stops after one search 99.6\% of the time ($-1.96$ when forced); 36.1-point YES/NO gap before search. \\ \rowsep
7 & \fc{Gemini}{3.8 Flash} & 5.05 & 6.7 & 23.3 & Largest gain when it chooses to search again ($-5.92$, 7/9 winner flips correct). & Falls back toward its parametric prior each week; omits the price from most rationales after a revision. \\
\bottomrule
\end{tabularx}
}
\vspace{-3mm}
\end{table*}

\vspace{-3mm}
\section{Forecast Quality}
\label{sec:quality}
\vspace{-1pt}

\emph{Claude Opus 5.5 is the most accurate of the seven models and Gemini 3.8 Flash the least, but every model trails Polymarket. Models identify most winners correctly; their probabilities show larger differences, particularly in competitive races (Table~\ref{tab:leaderboard}).}

\begin{figure*}[t]
  \centering
  \includegraphics[width=\textwidth]{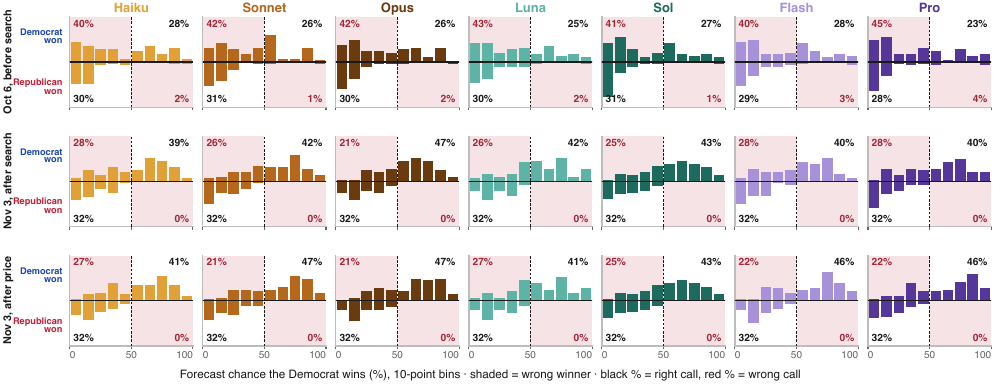}
  \caption{\textbf{Forecast drift by model.} 
  Forecasts across 110 broad-cohort races, from initial parametric knowledge (top) to T5 after search (middle) and market exposure (bottom). We group the probabilities of a Democratic victory into bins of 10 percentage points and plot the races won by Democrats above the axis and those won by Republicans below it. The shaded areas correspond to races in which the model predicted the wrong winner. We report the percentage of races called correctly in black and incorrectly in red. After search, every remaining error favors Republicans.}
  \label{fig:drift-bymodel}
  \vspace{-2mm}
\end{figure*}

\vspace{-1pt}
\textbf{Do correct calls imply accurate probabilities?}
At T5 after search, the seven models correctly predicted the winner in 93.6\% of the 506 resolved races on average, compared with 94.8\% for Polymarket (Table~\ref{tab:cohort-scores}).
The accuracy is lower when considering the 57 races in the competitive cohort (66.2\% for the models, 75.4\% for the market). One shortcoming of classification accuracy is that it treats all predictions that pick the correct winner equally, even though a 99\% prediction is more impressive than a 51\% prediction. The Brier loss corrects for this by rewarding predictions that are appropriately confident.
On Brier loss, Polymarket scores 3.53 against 4.39--5.05 for the models across all races, and 15.52 against 19.88--23.26 in the competitive cohort. 
Table~\ref{tab:leaderboard} ranks all seven models post-search: Claude Opus 5.5 is the most accurate, followed closely by GPT-6.1 Sol and Claude Sonnet 5.5, while Gemini 3.8 Flash is the least accurate. Within each provider family, the larger model achieves a lower Brier loss.
All models decrease their Brier loss after searching for T5 results (Fig.~\ref{fig:scorecard}). After seeing the market price, the best model Gemini 3.1 Pro gets within 0.2 of the market at T5. Model ranking, however, depends on the weighting of races, but the market is still the best for all except for Senate races (Fig.~\ref{fig:drift-bymodel}).

\vspace{-1pt}
\textbf{How surprising was the election?}
Democrats won 305 out of the 506 races (61\%) contested in the 2026 U.S. midterms.
At T1, Polymarket expected 276.1 Democratic victories, compared with 257.6--269.9 across the seven models.
By T5, these expectations had risen to 287.3 for Polymarket and 272.0--280.1 for the models, but still fell short of the eventual outcome.
The shortfall was concentrated in the competitive cohort, where Democrats won 45 out of 57 races, whereas Polymarket expected 33.2 Democratic victories and the models expected 26.1--29.0.

\vspace{-1pt}
\textbf{How do models differ from market forecasts?}
At T5, \emph{all seven models assigned systematically lower probabilities to Democratic victories than Polymarket}, with the largest differences concentrated in close races.
Models’ probabilities were on average between 7.6 to 12.7 percentage points below the market. How much of the difference between models and the market is due to miscalibration, and how much is due to the market predicting more accurately? To disentangle these factors, we reweigh the models’ predictions by shifting all predictions by their average distance to the market at T5. In formal terms:  $\delta_j = \frac{1}{N}\sum_{r=1}^{N} (m_{D,r}-p_{D,j,r})$, clipping probabilities to $[0, 1]$. Since Polymarket was still quoting odds at T5, this adjustment can be computed without reference to the actual election outcomes. 
The effect of this adjustment on Brier loss is shown below:
\par\noindent
\begingroup
\small
\setlength{\tabcolsep}{1pt}
\begin{tabular*}{0.98\columnwidth}{@{\extracolsep{\fill}}lrrr@{}}
\toprule
\textbf{Cohort} & \textbf{Races} &
\textbf{Offset (pp)} & \textbf{Gap removed} \\
\midrule
Competitive & 57  & $-7.6$ to $-12.7$ & \textbf{87\%} (81--93) \\
Broad      & 110 & $-6.7$ to $-11.7$ & \textbf{70\%} (58--79) \\
All races              & 506 & $-1.4$ to $-3.0$  & 19\% (13--25) \\
\bottomrule
\end{tabular*}
\par
\endgroup

In competitive races, this shifting the probabilities towards the market closes 87\% of the gap in Brier loss. 
The models also tend to order these races approximately as well as the market, although the market still does better across a range of decision thresholds (Figure~\ref{fig:murphy}), so this accounts for a lot of the difference between how well the models do.
Thus, much of the gap reflects how models \emph{translate their judgments into probabilities}, rather than a substantially different ordering of which races are more likely to be won by each party.
\emph{Therefore, models call winners almost as well as the market, but their probabilities lean too far toward the Republican in close races.}

\vspace{-1pt}
\textbf{Do models make the same mistakes?} Yes. After search, 
every model correctly predicts every race the Republicans won, so every remaining classification error are Republican calls in races won by Democrats; (Figure~\ref{fig:drift-bymodel}). Because the errors line up, averaging all seven models lowers Brier loss by only 0.05 across all races (0.23 in the broad cohort). The average still trails Claude Opus 5.5 because agreement across models reflects a shared error.

\begin{figure*}[t]
  \centering
  \includegraphics[width=\textwidth]{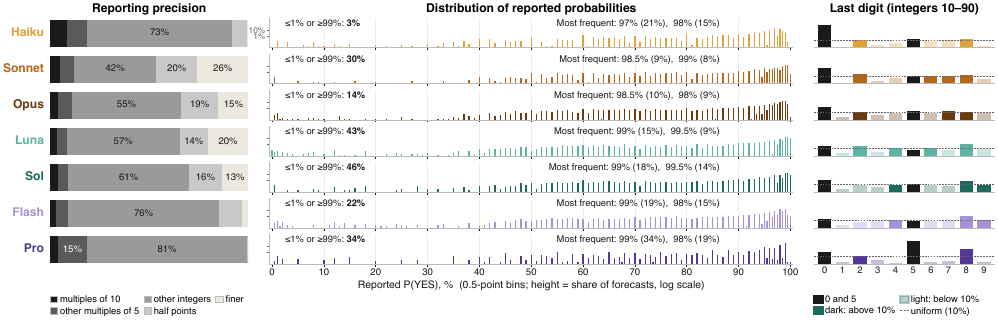}
  \vspace{-6mm}
  \caption{\textbf{How models report probabilities.}
  All forecasts from the main experiment. \emph{Left:} the reporting precision of each model. \emph{Middle:} share of forecasts at each reported probability (0.5-point bins, log scale), with the share of extreme forecasts ($\leq$1\% or $\geq$99\%, bold) and the two most frequent values. \emph{Right:} the distribution of the last digit for integer forecasts between 10 and 90; ; darker bars exceed the expected uniform 10\% (dashed), light bars fall below it, and 0 and 5 are in black.}
  \label{fig:heaping}
\end{figure*}

\begin{figure}[t]
  \centering
  \includegraphics[width=\columnwidth]{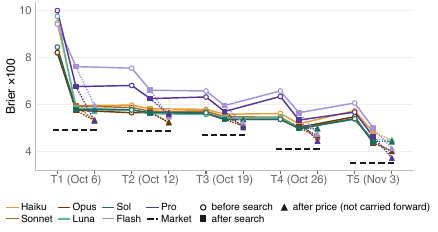}
  \caption{\textbf{Forecast Scorecard.} 
  Brier loss ($\times100$, lower is better) on the 506 races per week.
  The solid line follows the saved state, which carries each post-search forecast into the next week and withholds the price. After search, every model's loss falls in each successive week. The upward jumps for Gemini at each new week show its pre-search forecast revert towards its parametric prior.}
  \label{fig:scorecard}
  \vspace{-4mm}
\end{figure}

\vspace{-1pt}
\textbf{How do models report probabilities?} Each model has its own numeric habits (Figure~\ref{fig:heaping}). Gemini 3.1 Pro says exactly 99\% in 34\% of forecasts, Claude Haiku 5.5 says exactly 97\% in 21\%, and GPT-6.1 Sol puts 1\% or less, or 99\% or more, on 46\% of its forecasts, compared with 3\% for Haiku.

\vspace{-2mm}
\section{Search, Revise, and Commit}
\label{sec:revision}
\vspace{-1pt}
\emph{Agents often actively seek out new information to update their forecasts and become more accurate. This raises the question: Is additional information always valuable, or does its value depend on what agents already know and how they choose to search for new information?}

\vspace{-2pt}
\subsection{Converting Search Intentions to Useful Evidence}
\label{sec:search-to-evidence}
\vspace{-1pt}

\textbf{Do agents execute their research intentions?}
Not always. About 80\% of queries in the following weeks fail to include at least one evidence category requested in the corresponding research objective. For example, 37\% of research objectives ask for information about scandals, withdrawals, or candidate health, but only 8\% of the corresponding queries do. Agents often ask for comprehensive assessments that include multiple types of evidence (polls, fundraising, expert ratings, etc.), but then make queries that only cover a few types (usually candidate names and occasionally polling).

The agent’s queries are the only thing our search “tool” sees, so it’s possible to disentangle the agent’s step from the tool’s step. When a query includes a category of evidence that was requested in the research objective, our tool includes that category of evidence in the returned packet 97\% of the time. Including the category in the query is most important for event-specific evidence; for example, debate information is included in the packet 74\% of the time when debate is included in the query vs. 31\% of the time when debate is not included. Conditional on a requested evidence category not being included in the packet the agent receives, 91\% of the time the category was not included in the agent’s query and 9\% of the time it was not included because the tool didn’t find it. Opus includes 17\% of requested evidence categories in its queries (queries are short, averaging 60 characters), vs. 60\% for Luna/Sol. The gap between research objectives and actions seems mostly to be on the query-making side rather than the search-results side. It’s possible there’s a meaningful gap between identifying what information would be useful and actually searching for it in an explicit way. It doesn't always translate the research objective into an action.

\textbf{Who writes the best queries?} GPT-6 Luna and GPT-6.1 Sol keep the most of their plan in the query (60\%). Sol also refines its queries after reading results, excluding noisy sites and adding date bounds (\S\ref{app:model-directed-research}). Claude Opus 5.5 keeps the least (17\%). For example, on NC-11 it repeats nearly the same query for three consecutive weeks (T2--T4, Table~\ref{tab:nc11-queries-a}).

\textbf{Does search evidence improve forecasts?}
\emph{Does making these less-than-perfect research decisions still help when contemporary information is available?}
Agents produce forecasts using only their parametric knowledge at T1, then search and update. Search helps agents substantially improve their forecast accuracy, reducing their Brier loss by 2.57 points [1.76, 3.38] (reducing by 6.92 points [2.07, 11.55] for the more competitive cohort of elections). Gains from search occur in elections won by Democrats (-4.07 points) and elections won by Republicans (-0.83 points [-1.70, -0.18]). On average, agents revise their belief by 6.4\%, and 83\% of those revisions move toward the eventual winner of the race (90\% for Democratic races, 70\% for Republican races). In many cases, search corrects for outdated parametric knowledge, with agents changing their forecast by as much as 50 or 90 percentage points after retrieving information about redistricting or withdrawn candidates.

\textbf{Is the benefit attributable to relevant evidence or simply additional text?}
To test how much information the retrieval step is adding, \predictsq{} replays saved T5 states for the 38 races given either the original 9evidence packet or a 10packet sourced from off-topic searches,
Providing an empty evidence packet increases Brier loss by 3.53 points (95\% CI [2.10, 4.89]) relative to the original evidence, while a sham evidence packet increases Brier loss by 3.33 points (95\% CI [1.93, 4.85]). The difference between the sham and empty evidence packet is negligible (-0.13, 95\% CI [-0.39, 0.12]). Compared with an empty evidence packet, the search evidence shifts forecasts 3.5 points further toward the Democrat. This effect is mostly driven by races won by the Democrat (4.43 points), while for the 8 races won by the Republican the search evidence appears to provide no benefit (-0.04, 95\% CI [-2.74, 3.28]). Thus, the benefit of evidence appears to be driven by the information contained in the search results, rather than the presence of extra text.

\begin{figure}[t]
  \centering
  \includegraphics[width=\columnwidth]{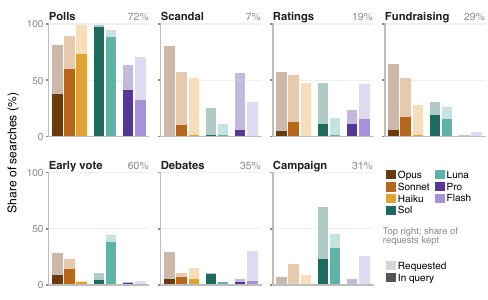}
  \caption{\textbf{Research objectives vs. search queries.}
  For each category, the share of each model's T2--T5 searches whose research objective requests it (full bar) and whose query also includes it (dark), over 13,999 searches that request at least one category. The share of requests kept, pooled over models, is also reported. Polls are the only category that most queries keep. Opus requests scandals in 81\% of its searches, yet includes it in 1\%.}
  \label{fig:search_requests}
  \vspace{-6mm}
\end{figure}

\begin{figure}[t]
  \centering
  \includegraphics[width=\columnwidth]{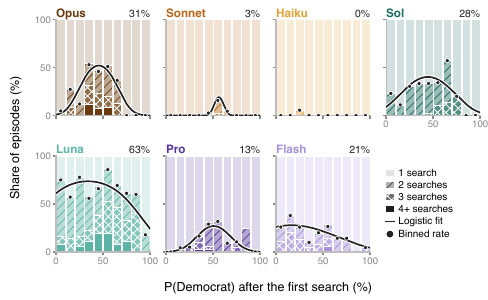}
  \vspace{-5mm}
  \caption{\textbf{When agents continue searching.}
  Bars give the share of each model's search episodes that used 4+, 3, 2 or 1 searches, binned by the agent's P(Democrat) after its first search (1,683 episodes in 85 races). Dots give the binned share that searched again, and lines are logistic fits with a quadratic term, with standard errors clustered by race. The number beside each model is the share of its episodes that continued past the first search.}
  \label{fig:search_continue}
  \vspace{-2mm}
\end{figure}

\subsection{When Should Agents Stop Searching?}
\label{sec:agentic-search}

\textbf{How do agents decide whether to continue researching?}
We run an ablation of each model to allow for multiple rounds of search (up to 5 rounds), where they decide whether further searching is useful. There is variation between models in terms of how often they opt to do more searching. After the first round of search, Claude Haiku 5.5 elects to do another round of search 0.4\% of the time, and Sonnet 5.5 3.2\% of the time, whereas GPT-6 Luna does so 63\% of the time (and at least 4 rounds of search 10.8\% of the time).

Multiple models show an ability to effectively identify when further searching is useful - when they are uncertain. As can be seen in Figure \ref{fig:search_continue}, there is an inverted-U shape to the current forecast when models elect to do more search. For example, Claude Opus 5.5 elects to continue searching 46\% of the time when it is around a coin flip, but only 3\% when it is more confident in its forecast. The effect is weaker for Gemini 3.1 Pro and GPT-6.1 Sol, whereas Luna elects to do additional search at all confidence levels.

\begin{table}[t]
  \centering
  \footnotesize
  \caption{\textbf{What the extra search is worth.}
  \emph{Cont.}: share of first decisions that continue.
  \emph{Chosen}: additional searches that agents voluntarily made at T2--T5. We report the change in Brier loss ($\times 100$), how often the forecast moved toward the winning candidate, and how many of the changes in predicted winner were correct.
\emph{Forced}: we ask the agent to search once more after it chooses to stop (71 races at T5). A negative change in Brier loss indicates an improvement. We omit entries where the agent chose to search again fewer than ten times. \emph{Rank}: by the forced change in Brier loss; rank 1 gains least from a forced search, so it leaves the least unused when it stops.}
  \label{tab:stopping}
  \setlength{\tabcolsep}{2.2pt}
  \begin{tabular}{lrrrrrr}
  \toprule
   & & \multicolumn{3}{c}{Chosen search} & Forced & \\
  \cmidrule(lr){3-5}\cmidrule(lr){6-6}
  Model & Cont. & $\Delta$Brier & To win. & Flips & $\Delta$Brier & Rank \\
  \midrule
  Sol    & 27.6\% & $-1.22$ & 60\%  & 2/2   & $-0.30$ & 1 \\
  Pro    & 12.8\% & $+0.56$ & 45\%  & 1/3   & $-0.36$ & 2 \\
  Luna   & 63.0\% & $-1.00$ & 56\%  & 7/15  & $-0.54$ & 3 \\
  Opus   & 31.2\% & $-2.23$ & 69\%  & 7/7   & $-0.91$ & 4 \\
  Sonnet &  3.2\% & --      & --    & --    & $-0.96$ & 5 \\
  Flash  & 21.5\% & $-5.92$ & 70\%  & 7/9   & $-1.21$ & 6 \\
  Haiku  &  0.4\% & --      & --    & --    & $-1.96$ & 7 \\
  \midrule
  All    & 24.7\% & $-2.02$ & 61\%  & 24/36 & $-0.90$ & \\
  \bottomrule
  \end{tabular}
  \vspace{-4mm}
\end{table}

\textbf{Who is the best stopper?} Claude Opus 5.5 (Fig.~\ref{fig:search_continue}, Table~\ref{tab:stopping}): it searches again mostly when unsure, and every winner it flipped on a voluntary search was right (7/7). GPT-6.1 Sol stops well too, with the least to gain from a forced search ($-0.30$). Claude Haiku 5.5 is the worst: it almost never continues (0.4\%) and gains the most when forced ($-1.96$). Gemini 3.1 Pro is the only model whose voluntary extra searches make it worse ($+0.56$), while GPT-6 Luna searches too often, flipping winners correctly only 7 of 15 times. Gemini 3.8 Flash gains the most from the extra searches it chooses ($-5.92$), largely because its first search helps it least ($-1.8$ at T1).

\textbf{Does further search help after an agent decides to stop?}
To investigate the source of the marginal benefit from extension, we re-run a subset of simulations by replaying states at which the agent voluntarily chose to stop searching and forcing the agent to take one additional search step.
Across 71 races, this yields a large performance gain of $0.90$ Brier points ($[0.45, 1.43]$) (Table~\ref{tab:stopping}), which is similar to the information gain from a self-selected search in the same design ($0.75$).
This suggests that the agent's decision to stop searching is not highly informative about the expected value of the next search.
The performance gain from the forced search is again concentrated in races where the Democrat wins ($-1.27$), while the performance in races where the Republican wins does not improve markedly ($+0.22$, $[-0.35, 0.78]$).
As above, we also replay stopped states and then give the agent either (i) the opportunity to revise its answer, (ii) the results of an extra search, or (iii) a sham search of matching length.
We find that two-thirds of the performance gain comes from the new information ($0.59$ of $0.92$ points), while one-third comes from the opportunity to revise ($0.33$ points).
Taken together, these findings indicate that although the average benefit of additional search declines as the agent gathers more information, there are some cases in which a search trajectory that is voluntarily terminated by the agent would have benefited from gathering additional evidence.

\subsection{How does Information Shape Belief Revision?}
\label{sec:factorial}

\textbf{Does the value of information depend on what is already known?}
To determine whether previous research, current evidence, and external market information help improve forecasts, \predictsq{} performed a complete $2\times2\times2$ factorial experiment crossing three different inputs to forecasters: saved history from prior rounds ($H$), new evidence gathered from a web search ($E$), and the contemporaneous market price ($M$). Figure~\ref{fig:lattice} shows the effects of these information inputs on forecast accuracy in 37 races at T5, of which 29 (78\%) were won by the Democrat. When forecasters receive none of these pieces of information, they achieve a Brier loss of 44.7. 
Each type of information, when received in isolation, improves forecast accuracy: new evidence reduces loss to 22.2, saved history reduces it to 25.6, and market price reduces it to 35.7. However, these sources of information overlap, so once forecasters receive new evidence, adding the market price reduces Brier loss to 20.4, and adding history leaves it at 22.2. Giving forecasters all three pieces of information yields a Brier score of 21.1, compared to 16.6 for the market itself.

These results reveal \emph{diminishing marginal returns to information} in that, while each piece of information helps improve forecasts when used in isolation, each provides information that is at least partially redundant with the others.
In statistical terms, every two-way interaction is positive, meaning that forecasters receive less accuracy from two pieces of information together than they would if the pieces of information were complementary (Figure~\ref{fig:lattice}). In particular, evidence from search provides the majority of predictive value, while previous research and market information have considerably less value once new evidence is available.

\textbf{Do agents revise their forecasts upon learning the prediction market price?}
After each search, agents observe the Polymarket price at the same time. When the Polymarket price is revealed, agents improve their Brier loss by 0.61 points [0.44, 0.78] at T1 and 0.42 points [0.30, 0.55] across all races. When focusing on the more competitive cohort of races, Brier loss at T5 decreases by 2.35 [1.57, 3.10] points, a larger magnitude than in the full sample. Although agents' forecasts move toward market prices, they do not fully incorporate the signal. On average, the Polymarket price reveal only decreases the distance between the models' and market's probabilities by 27\% at T5. Furthermore, even in weeks where Polymarket prices were not revealed, a one-point market movement was only associated with a 0.37 point movement in agents' forecasts [0.29, 0.46].

\textbf{Which models listen to the market?} The 27\% average hides a split by provider under the same prompt (\S\ref{app:market-responses}). Gemini 3.1 Pro and 3.8 Flash move about halfway toward the Polymarket price, the Claude models about a quarter of the way, GPT-6 Luna changes its forecast only 12\% of the time, and GPT-6.1 Sol keeps its forecast unchanged. Given the price and nothing else, forecasts only reach a Brier loss of 35.7, while the market itself scores 16.6 (Figure~\ref{fig:lattice}): ten search results move forecasts much further from their priors than an accurate price does.

Therefore, although agents retrieve useful evidence, they \emph{fail to query for information they intended to retrieve and forgo potential gains from search by stopping prematurely}. Furthermore, agents' reactions to new information depend on the model and diminish as more information is gathered.



\vspace{-1mm}
\section{Controlled Counterfactuals}
\label{sec:comparisons}
\vspace{-0.5mm}
\emph{Keeping the forecasting problem fixed, do different models give different forecasts for the same problem? If so, how much comes from differences in their retrieved evidence vs. differences in how the models process information?}

\vspace{-2mm}

\subsection{Why Do Forecasters Disagree?}
\label{sec:disagreement}

\textbf{Do models disagree because they find different pieces of evidence?} In the researcher-forecaster crossover experiment we had each of the seven models forecast both off of their own search results and off of each other models’ search results. When different models are given different search results, then differences in their forecasts can come from either the content of the search results or from differences between how different models process information. To disentangle these two sources of variation we gave all of the models the same evidence packet. For the 120 T2 races we find that, on average, the standard deviation across models in their probability that the Democrat wins decreases from 8.13 percentage points (when given no evidence) to 3.58 (95\% CI [3.10, 4.09]) when they are all given their own search results and to 2.44 (95\% CI [2.18, 2.73]) when they are all given the same evidence. The vast majority of the difference between models disappears once we give them evidence even if the evidence they are seeing is different. Giving them the same evidence further decreases the standard deviation by 1.14 (95\% CI [0.85, 1.46]) percentage points or 32\%. When we replayed the experiment on 34 T5 races, the standard deviation across models similarly decreased from 6.27 to 3.76 when we gave them all the same evidence packet.

\textbf{Does sharing evidence eliminate disagreement?} Identical reruns have a 1.60 standard deviation in percentage points, so the spread between models looking at the same evidence is only about 1.8 higher, despite it varying a lot. This suggests that the models' predictions are not entirely determined by the evidence packets they're given \emph{the model interpreting the packet still matters}. The accuracy of the evidence packets relative to what each model retrieves on its own doesn't seem to be any better. The ATE of replacing a model's evidence packet with another model's is $+0.02$ Brier points ($[-0.14, 0.22]$) for T2 questions and ($-0.54$ ($[-1.24, 0.13]$) for T5 questions. So it doesn't seem like the evidence is particularly useful for changing the models' predictions (in either direction) at either timepoint.

\begin{figure}[t]
  \centering
  \includegraphics[width=\columnwidth]{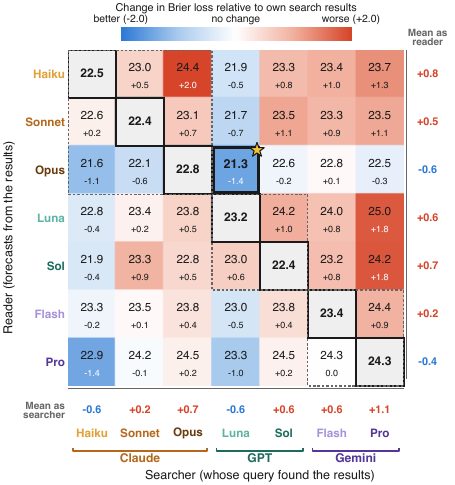}
  \caption{\textbf{Whose search helps whom.}
  On 71 hard Election Day races (T5), each cell gives the Brier loss ($\times 100$, lower is better) and its change relative to the reader's own search results (diagonal).
  GPT-6 Luna and Claude Haiku 5.5 help other readers the most
  ($-0.6$ each), while Gemini 3.1 Pro hurts the most
  ($+1.1$). Opus 5.5 benefits most from others ($-0.6$). The best observed pairing ($\star$) is Luna's results read by Opus (21.3).}
  \label{fig:crossover}
  \vspace{-4mm}
\end{figure}

\textbf{Who searches well, and who reads well?} Searching well and forecasting well come apart (Figure~\ref{fig:crossover}). GPT-6 Luna and Claude Haiku 5.5 retrieve the results that help other models most ($-0.6$ each on average), while Gemini 3.1 Pro's results hurt nearly every other model ($+1.1$). Claude Opus 5.5 is the reverse of Haiku: its results make every other model worse ($+0.7$), yet it gains the most from reading another model's results ($-0.6$). As a result, the best forecaster on the 71 hardest races is a team: Luna searching for Opus scores 21.3, ahead of every model working alone (best: Sol, 22.4). Haiku searching for Opus scores 21.6. Reversed, Opus searching for Haiku scores 24.4 (Table~\ref{tab:hybrid-pipeline}).

\vspace{-2mm}

\subsection{Does Presentation Change the Forecast?} \label{sec:presentation}
\vspace{-0.25mm}

\textbf{Do models distinguish a poll's numerical evidence from its provenance?}
How should we interpret a poll? To answer this question, we vary the name of the organization attributed to releasing a poll while holding its content fixed. We add a synthetic poll showing one candidate leading 48-44 among 600 likely voters to real-world polling data from 38 races. When we attribute the poll to a non-partisan organization, our forecasts move an average of 7.26 percentage points towards the leading candidate. When we attribute the poll to the leading candidate’s campaign, our forecasts move only 2.31 percentage points, a difference of 4.95 percentage points [4.01, 5.93]. We find evidence of source-dependence in all 7 of the models we study, but the effect is substantially larger in some than others. We also find that people respond more strongly to polls attributed to the trailing candidate’s campaign (8.68 percentage points). This finding is consistent with existing theoretical models that suggest people should treat unfavorable polls released by campaigns as more informative than favorable ones.
Because the poll is fabricated, this otherwise reasonable rule backfires: the trailing-campaign label raises Brier loss from 22.3 without the poll (24.3 with the nonpartisan label) to 25.8 (Figure~\ref{fig:lattice-sponsor}). Thus, a fake ``unfavorable'' internal poll moves AI forecasters more than a neutral one.

\begin{table*}[t]
\centering
\footnotesize
\newcommand{\rowsep}{\arrayrulecolor{black!18}\specialrule{0.3pt}{0.8pt}{0.8pt}\arrayrulecolor{black}}
{
\caption{\textbf{Provider family shapes forecasting style; size shapes accuracy and stopping.} Summary across seven models. Brier loss is $\times100$, lower is better. Memory compares each week's forecast pre-search with the saved belief from the week before (T2--T5, all races).}
\label{tab:family-vs-size}
\setlength{\tabcolsep}{4pt}
\renewcommand{\arraystretch}{1.12}
\begin{tabularx}{\textwidth}{@{}p{2.6cm} X X X@{}}
\toprule
\textbf{Behavior} & \textbf{Claude (Haiku, Sonnet, Opus 5.5)} & \textbf{GPT (GPT-6 Luna, GPT-6.1 Sol)} & \textbf{Gemini (3.8 Flash, 3.1 Pro)} \\
\midrule
Reaction to the market price (\S\ref{sec:factorial}, \S\ref{sec:rationales}) & Moves about a quarter of the way; Opus and Sonnet omit the price from about 3\% of rationales. & Most stubborn: Sol never moves; Luna updates 12\% of the time. & Moves about halfway, yet omits the price from 69--75\% of rationales when the price moved it. \\ \rowsep
Query style (\S\ref{sec:search-to-evidence}, Fig.~\ref{fig:search_requests}) & Short queries: Opus averages 60 characters and keeps 17\% of planned categories. & Detailed queries keep 60\% of planned categories; Sol adds date bounds and site exclusions. & Long Boolean OR queries; Pro's results hurt other readers most ($+1.1$). \\ \rowsep
Searching again (\S\ref{sec:agentic-search}, Tab.~\ref{tab:stopping}) & Splits by size: Opus 31.2\% with a clean inverted U and 7/7 correct flips; Sonnet 3.2\%; Haiku 0.4\%. & Searches most: Luna 63\%, even when confident; Sol 27.6\%. & In between: Flash 21.5\% ($-5.92$ when it does); Pro 12.8\% ($+0.56$, worse). \\ \rowsep
Memory across weeks (Figs.~\ref{fig:anatomy}, \ref{fig:scorecard}) & Carries its saved belief forward: within 2 points in 95--98\% of forecasts. & Sol carries it forward almost exactly (99.8\%); Luna less so (92\%; 68\% in competitive races). & Flash carries it forward (98.5\%); Pro drifts most (86\%; 54\% in competitive races) and moves toward its parametric prior in 11\% of forecasts. \\ \rowsep
Size within family (Tab.~\ref{tab:leaderboard}, Figs.~\ref{fig:heaping}, \ref{fig:yesno}) & Opus 4.39 $<$ Sonnet 4.46 $<$ Haiku 4.83. Haiku has the worst YES/NO gap (36.1) and the most to gain from a forced search ($-1.96$), yet ties for the best results for others ($-0.6$). & Sol 4.44 $<$ Luna 4.53. Luna has an 18.2-point YES/NO gap but ties for the best results for others ($-0.6$); Sol puts $\le$1\% or $\ge$99\% on 46\% of forecasts. & Pro 4.65 $<$ Flash 5.05. Pro says exactly 99\% in 34\% of forecasts; Flash gains $-1.21$ from a forced search vs.\ $-0.36$ for Pro. \\
\bottomrule
\end{tabularx}
}
\vspace{-2mm}
\end{table*}

\begin{table*}[t]
\centering
\footnotesize
\newcommand{\rowsep}{\arrayrulecolor{black!18}\specialrule{0.3pt}{0.8pt}{0.8pt}\arrayrulecolor{black}}
{
\caption{\textbf{Best search--reader teams and a recipe for an AI forecaster.} Top: strongest and weakest pairs from Figure~\ref{fig:crossover} (71 hardest Election Day races; Brier $\times100$, lower is better; each model working alone scores 22.4--24.3). Bottom: what our results recommend for each stage of a forecasting loop.}
\label{tab:hybrid-pipeline}
\setlength{\tabcolsep}{4pt}
\renewcommand{\arraystretch}{1.12}
\begin{tabularx}{\textwidth}{@{}p{3.0cm} X p{3.5cm}@{}}
\toprule
\textbf{Team or stage} & \textbf{Recommendation and evidence} & \textbf{Score / Reference} \\
\midrule
\multicolumn{3}{@{}l}{\textit{Searcher $\to$ reader pairs}} \\ \rowsep
Best pair & \textbf{GPT-6 Luna searches, Claude Opus 5.5 reads.} Lowest loss of any model working alone or in a pair (best alone: Sol, 22.4; Opus alone: 22.8). & \textbf{21.3} ($-1.4$ vs.\ Opus alone) \\ \rowsep
Best value pair & \textbf{Claude Haiku 5.5 searches, Opus reads}; \textbf{Luna searches, Sonnet reads} is close behind (21.7). The cheap model searching for Opus beats Opus searching for itself. & \textbf{21.6} ($-1.1$ vs.\ Opus alone) \\ \rowsep
Reversed pair & \textbf{Opus searches, Haiku reads.} Flipping the best value pair costs 2.8 points. & 24.4 ($+2.0$ vs.\ Haiku alone) \\ \rowsep
Worst pair & \textbf{Gemini 3.1 Pro searches, Luna reads.} Worst cell in the matrix. & 25.0 ($+1.8$ vs.\ Luna alone) \\
\midrule
\multicolumn{3}{@{}l}{\textit{Recipe by stage}} \\ \rowsep
1.\ Search & Use \textbf{GPT-6 Luna} (keeps 60\% of planned categories, $-0.6$ for readers) or \textbf{Claude Haiku 5.5} ($-0.6$, cheapest). Avoid Opus ($+0.7$) and Gemini Pro ($+1.1$) as searchers. & \S\ref{sec:search-to-evidence}, Figs.~\ref{fig:search_requests}, \ref{fig:crossover} \\ \rowsep
2.\ Decide when to stop & Use \textbf{Claude Opus 5.5} (searches again when unsure, 7/7 correct flips), or require at least two searches for early stoppers such as Haiku ($-1.96$ when forced) and Flash ($-1.21$). & \S\ref{sec:agentic-search}, Tab.~\ref{tab:stopping} \\ \rowsep
3.\ Read and forecast & Use \textbf{Claude Opus 5.5}: most accurate (4.39), best reader ($-0.6$), names the price in $\sim$97\% of rationales when the price moves it. & Tab.~\ref{tab:leaderboard}, \S\ref{sec:rationales} \\ \rowsep
4.\ Memory & \textbf{Drop prior-week history} once fresh evidence and the price are present: it adds nothing on top of evidence and raises loss from 20.4 to 21.1 with the price. & Fig.~\ref{fig:lattice}, \S\ref{app:search-history} \\ \rowsep
5.\ Market price & If live odds are allowed, \textbf{Gemini 3.1 Pro} ends within 0.2 of Polymarket because it moves halfway to the price; GPT-6.1 Sol ignores the price. & \S\ref{sec:quality}, \S\ref{app:market-responses} \\
\bottomrule
\end{tabularx}
}
\vspace{-2mm}
\end{table*}

\vspace{-0.25mm}
\textbf{Do provenance effects generalize to real polls?}
By contrast, in the post-election poll replay experiment, in which real (nonpartisan) polls were used in 78 races, changing the source label had a similar but smaller effect. Polls attributed to an independent source shifted model predictions 0.66 points towards the poll's leading candidate [95\% CI: 0.35, 1.01], but only -0.11 points [-0.41, 0.19] when attributed to the leading candidate's campaign, leading to a discount of 0.77 points [0.41, 1.16]. In competitive races, this effect was slightly stronger at 1.09 points [0.55, 1.65].

\vspace{-0.25mm}
Together, these experiments show that forecasting models discount polls attributed to the leading candidate's campaign.
Although these results demonstrate that forecasting models respond to the provenance of polling sources, this does not imply that they are responding in a way that would be expected to improve accuracy. Indeed, when partisan polls were flagged in 143 races, there was no clear effect on forecasting accuracy (Brier effect: +0.12 [-0.27, 0.52]). So while forecasting models appear to respond to information about polling sources, there is no clear evidence that they respond in a way that improves accuracy.

\vspace{-2mm}

\subsection{Do Rationales Explain What Changed?}
\label{sec:rationales}

\textbf{Do agents know what caused their forecast revisions? }
We can answer this question using \predictsq{}, because (i) we record the agents’ probabilities at intermediate stages of the exercise, and (ii) we manipulate the specific inputs to each agent’s forecast. We find that agents’ explanations consistently refer to the relevant new evidence (all 42 instances of large revisions that we were able to manually code mention new facts), but are far less informative about how this evidence interacted with previous beliefs (only 14\% of explanations explicitly mention the previous forecast, and only 21\% explain the magnitude of the revision).

\vspace{-0.25mm}
\textbf{Do cited sources actually impact predictions?} To test this, we can remove one of the sources the model explicitly cites in its rationale, and compare the new forecast with a matched rerun of the original prompt. Removing a cited source only changes the probability by 0.28 percentage points more than a repeat. This suggests that while citations may help us understand what the model can talk about, they're a fairly poor signal of which sources actually drive its predictions.

\vspace{-0.25mm}
\textbf{Do agents acknowledge other consequential inputs?}
Even for the most straightforward form of evidence (market information), models do not always explain how this evidence influenced their belief. When prompted for their reasoning after revising by at least 5\%, in 50\% of 1001 cases, models do not mention the newly revealed market price in their explanation. Gemini models are particularly likely not to mention the revealed price (75\% and 69\%), but even Claude Opus and Sonnet fail to mention the revealed price around 3\% of the time. By contrast, in the poll sponsor intervention, models mention the (truthfully) attributed source of the poll in 76-100\% of labeled cases.
Gemini is therefore the family that follows the market most and mentions it least.

\vspace{-0.25mm}

\textbf{Why sharing evidence may not be enough.} Sharing evidence helps resolve disagreements, but it is far from sufficient, as the models interpret the same piece of evidence in different ways. Further, the models are susceptible to framing effects and do not fully explain their revisions. Therefore, merely sharing evidence between agents may not be sufficient to resolve disagreements.

\vspace{-2mm}
\subsection{Practical Takeaways} 
\label{sec:takeaways}

Two patterns cut across the experiments. First, forecasting style appears to vary more by provider family than by model size (Table~\ref{tab:family-vs-size}): Gemini follows the market and often leaves it out of its explanations, GPT writes careful queries and searches often, and Claude splits by size on whether to keep searching. Every model carries its saved beliefs from week to week, GPT-6.1 Sol most faithfully (99.8\% of forecasts within 2 points) and Gemini 3.1 Pro least (86\%), so memory is neither a family trait nor a size trait.
Second, within each family, size shapes accuracy, \textsc{YES}/\textsc{NO} coherence and stopping: the larger model is always more accurate, while smaller models stop too early and break YES/NO coherence before search in the Claude and GPT families. Because searching and reading come apart, the strongest forecaster on hard races is a team, and Table~\ref{tab:hybrid-pipeline} turns the results into a recipe for each stage of a forecasting loop.

\vspace{-2mm}
\section{Conclusion}
\label{sec:conclusion}
\vspace{-0.25mm}
\predictsq{} provides a longitudinal record of seven frontier LLMs forecasting the 2026 U.S. midterm elections over five weeks, enabling counterfactual replays. Models correctly identify most winners, but their probabilities show systematic errors in competitive races. Search improves performance, but agents sometimes miss or partially incorporate useful information. Forecasters disagree even with the same evidence, and their explanations only partially account for the revisions. Model choice matters at every stage: the most accurate forecaster is not the best searcher, and a two-model team scores better than any model working alone. Thus, \predictsq{} evaluates AI forecasters on both their predictive accuracy, and \emph{how} they acquire evidence, revise, and explain their predictions.

\section*{Acknowledgments}
Brian Jabarian is the founding Scientific Director of the Polymarket Institute, but does not receive any personal compensation.
Polymarket has provided an unrestricted gift to Carnegie Mellon University to support Jabarian's research on prediction markets, but none of this gift was used to fund this study. All the data used from Polymarket is public and accessible at \url{https://swingstatebench.com}. The GitHub repository is accessible at \url{https://github.com/nextBillyonair/SwingState}. 
Exa provided Niloofar Mireshghallah with search credits, and OpenAI provided Chip Huyen with GPT API credits, both of which were used in this study. Polymarket, Exa, and OpenAI had no control over the editorial content of this manuscript, and the decision to publish this manuscript was solely up to the authors.

\section*{Impact Statement}
People increasingly turn to AI agents to make sense of current events and form expectations about the future. In the context of elections, these expectations can influence people's political beliefs and decisions. One concern raised by our work is that AI forecasters can be quite accurate while still overlooking important information or responding differently to the same evidence. We hope that \predictsq{} will help researchers better understand these behaviors and develop more reliable forecasting agents. Studying how models respond to different sources and presentations of evidence may also reveal ways in which their predictions can be manipulated. Finally, our results reflect a particular election, and we caution against drawing conclusions about the political biases of these models more generally.


\clearpage


\bibliography{example_paper}
\bibliographystyle{icml2026}

\newpage
\appendix
\onecolumn


\section{Implementation Details}
\label{app:implementation}

\subsection{Data Release}
\label{app:data-availability}
We make \predictsq{}'s forecasts, search records, and visualizations
available at \url{https://swingstatebench.com}, and the
accompanying traces are available at \url{https://github.com/nextBillyonair/SwingState}.

\subsection{Model Identifiers and Configuration}
\label{app:model-configuration}
Table~\ref{tab:model-inventory} lists the seven model used in \predictsq{}, along with their API identifiers.

\begin{table*}[h]
\centering
\small
\caption{Models in the \predictsq{} archive. Forecast counts refer to parsed forecast records, including flagged reconstructions and replays where applicable.}
\label{tab:model-inventory}
\begin{tabular}{lllr}
\toprule
Model & Provider & API model identifier & Forecast records \\
\midrule
Claude Haiku 5.5 & Anthropic & \texttt{claude-haiku-5-5} & 17,456 \\
Claude Sonnet 5.5 & Anthropic & \texttt{claude-sonnet-5-5} & 17,592 \\
Claude Opus 5.5 & Anthropic & \texttt{claude-opus-5-5} & 17,779 \\
GPT-6 Luna & OpenAI & \texttt{gpt-6-luna} & 18,196 \\
GPT-6.1 Sol & OpenAI & \texttt{gpt-6.1-sol} & 17,715 \\
Gemini Flash 3.8 & Google & \texttt{gemini-3.8-flash} & 17,226 \\
Gemini Pro 3.1 (preview) & Google & \texttt{gemini-3.1-pro-preview} & 17,217 \\
\bottomrule
\end{tabular}
\end{table*}

\subsection{Exa Search Parameters}
\label{app:exa-exclusions}
We use the Exa Search API with  \texttt{type=instant}, \texttt{numResults=10}, and \texttt{contents.highlights=true}. 
We do not restrict searches by publication date, as all searches are performed live. 

\paragraph{Excluded domains.}
We excluded the following 22 domains to limit exposure to prediction-market prices during web search:
\begin{quote}
\small
\texttt{polymarket.com},
\texttt{polymarket.us},
\texttt{kalshi.com},
\texttt{novig.com},
\texttt{novig.us},
\texttt{prophetx.co},
\texttt{getprophetx.co},
\texttt{prophetx.info},
\texttt{manifold.markets},
\texttt{predictit.org},
\texttt{metaculus.com},
\texttt{limitless.exchange},
\texttt{myriad.markets},
\texttt{opinion.trade},
\texttt{opinion.trading},
\texttt{smarkets.com},
\texttt{betfair.com},
\texttt{iem.uiowa.edu},
\texttt{iemweb.biz.uiowa.edu},
\texttt{prediction.com},
\texttt{politicalbetting.com},
and \texttt{prophetarena.co}.
\end{quote}
Agents may still encounter market prices in news articles and other relevant sources.

\paragraph{Archived retrieval fields.}
\predictsq{} records all the information generated for each Exa search, including the API payload, Exa's raw response, timestamps, and retrieved results. 
The evidence packet contains 10 results, including its rank, URL, title, reported publication date, and highlighted text.

\subsection{Election Universe and Contract Mapping}
\label{app:contract-mapping}

\begin{table}[h]
\centering
\caption{State-level coverage of election questions for the 2026 U.S. midterms, encompassing all 435 House, 35 Senate, and 36 gubernatorial races contested.}
\label{tab:state-coverage}
\footnotesize
\setlength{\tabcolsep}{3pt}
\renewcommand{\arraystretch}{1.0}

\begin{tabular}{llrcc@{\hspace{12pt}\vrule\hspace{12pt}}llrcc}
\toprule
State & Code & House & Senate & Governor &
State & Code & House & Senate & Governor \\
\midrule
Alabama & AL & 7 & $\checkmark$ & $\checkmark$ &
Montana & MT & 2 & $\checkmark$ & \\

Alaska & AK & 1 & $\checkmark$ & $\checkmark$ &
Nebraska & NE & 3 & $\checkmark$ & $\checkmark$ \\

Arizona & AZ & 9 & & $\checkmark$ &
Nevada & NV & 4 & & $\checkmark$ \\

Arkansas & AR & 4 & $\checkmark$ & $\checkmark$ &
New Hampshire & NH & 2 & $\checkmark$ & $\checkmark$ \\

California & CA & 52 & & $\checkmark$ &
New Jersey & NJ & 12 & $\checkmark$ & \\

Colorado & CO & 8 & $\checkmark$ & $\checkmark$ &
New Mexico & NM & 3 & $\checkmark$ & $\checkmark$ \\

Connecticut & CT & 5 & & $\checkmark$ &
New York & NY & 26 & & $\checkmark$ \\

Delaware & DE & 1 & $\checkmark$ & &
North Carolina & NC & 14 & $\checkmark$ & \\

Florida & FL & 28 & $\checkmark$ & $\checkmark$ &
North Dakota & ND & 1 & & \\

Georgia & GA & 14 & $\checkmark$ & $\checkmark$ &
Ohio & OH & 15 & $\checkmark$ & $\checkmark$ \\

Hawaii & HI & 2 & & $\checkmark$ &
Oklahoma & OK & 5 & $\checkmark$ & $\checkmark$ \\

Idaho & ID & 2 & $\checkmark$ & $\checkmark$ &
Oregon & OR & 6 & $\checkmark$ & $\checkmark$ \\

Illinois & IL & 17 & $\checkmark$ & $\checkmark$ &
Pennsylvania & PA & 17 & & $\checkmark$ \\

Indiana & IN & 9 & & &
Rhode Island & RI & 2 & $\checkmark$ & $\checkmark$ \\

Iowa & IA & 4 & $\checkmark$ & $\checkmark$ &
South Carolina & SC & 7 & $\checkmark$ & $\checkmark$ \\

Kansas & KS & 4 & $\checkmark$ & $\checkmark$ &
South Dakota & SD & 1 & $\checkmark$ & $\checkmark$ \\

Kentucky & KY & 6 & $\checkmark$ & &
Tennessee & TN & 9 & $\checkmark$ & $\checkmark$ \\

Louisiana & LA & 6 & $\checkmark$ & &
Texas & TX & 38 & $\checkmark$ & $\checkmark$ \\

Maine & ME & 2 & $\checkmark$ & $\checkmark$ &
Utah & UT & 4 & & \\

Maryland & MD & 8 & & $\checkmark$ &
Vermont & VT & 1 & & $\checkmark$ \\

Massachusetts & MA & 9 & $\checkmark$ & $\checkmark$ &
Virginia & VA & 11 & $\checkmark$ & \\

Michigan & MI & 13 & $\checkmark$ & $\checkmark$ &
Washington & WA & 10 & & \\

Minnesota & MN & 8 & $\checkmark$ & $\checkmark$ &
West Virginia & WV & 2 & $\checkmark$ & \\

Mississippi & MS & 4 & $\checkmark$ & &
Wisconsin & WI & 8 & & $\checkmark$ \\

Missouri & MO & 8 & & &
Wyoming & WY & 1 & $\checkmark$ & $\checkmark$ \\

\midrule
\multicolumn{10}{l}{\textit{Totals:}
House = 435;\quad Senate = 35;\quad Governor = 36} \\
\bottomrule
\end{tabular}
\end{table}

\predictsq{} profiles 506 election outcomes, listed in Table~\ref{tab:state-coverage}. 
For an election, Polymarket can have multiple binary (\textsc{YES}/\textsc{NO}) contracts that refer to the same underlying election, just with different outcomes. 
We provide the full Polymarket question and contract in our release, linked to \predictsq{}'s identifiers, prompts, search results, and model forecasts.

\subsection{Counterfactual Treatment Conditions}
\label{app:treatment-conditions}

Table~\ref{tab:treatments} summarizes each condition tested by our counterfactual replays. 
Here, we describe each factor discussed in \S\ref{sec:suite-counterfactuals} with more detail.
Every arm re-sends a saved forecasting request as a single message to the model, with one condition changed and all other information held constant. 
Within a treatment, all arms share the same model settings when queried.
At T5, we select a common set of 40 races on which we run most of our counterfactual experiments. We refer to these as the core set of races.

\textbf{History.}
In our experiments, an agent will read the current week's search results in two formats: with and without its prior history. This history includes all earlier pre-search and post-search forecasts, their rationales, and search results.
We study a $2\times2\times2$ factorial design, where each model is probed eight times, under different permutations of controls for saved history ($H$), the current T5 search results ($E$), and the T5 market quote ($M$), from parametric knowledge ($K$) to all three components ($HEM$).
Market prices are never carried forward in any of our experiments.

\textbf{Evidence.}
We keeps each agent's T5 research objective and query fixed, then vary the search results it receives. We give the agent one of five sets of results, all presented in the same format: (i) its own search results, (ii) the results of a common query (``\emph{event} latest polls and news''), which are the same for all models forecasting a given race, (iii) results unrelated to the election, (iv) its own results with references to prediction markets and odds removed, or (v) a message stating that the search returned no results.
For (iii), we collect 282 web results from 40 fixed queries (e.g., ``fall foliage peak dates 2026''). We exclude results that mention polls, elections, parties, offices, candidates, forecasts, odds, or the state in which the race takes place. We match the number of results and the length of the highlighted passages to those of the agent's original search.
For (iv), we remove any sentence containing \emph{Polymarket, Kalshi, prediction market, betting, bettors, odds, traders}, or a price in cents. We only run this condition when at least one such sentence is present in the original results.
We do not reveal the market price and randomize the order of the conditions for each model and race.

\textbf{Researcher--forecaster crossover.}
We perform the crossover at T2 and T5. 
At T2, we give each of the seven models its own search results, as well as the search results from each of the six other models. We do this for 120 races (40 randomly selected, 40 selected from competitive races, and 40 selected where models were "surprised", i.e. disagreed with the market price). 
For each race, we evaluate all 49 combinations of models and compare their forecasts with those made without search results. Each set contains the ten original search results.
At T5, we repeat the experiment on the 120 races, and expand to an  additional 35 hard races. For the latter 35 races, we run the experiment on November 4 using search results saved before the polls closed.

\textbf{Source attribution.}
\emph{Synthetic poll.} At T3 (40 races) and on the T5 core set (40 races), we add a synthetic poll at the end of the search results. The poll is of 600 likely voters, conducted October 29--31, with one candidate leading 48--44, 8\% undecided, and a margin of error of $\pm4$ points. We keep the poll fixed and change only who is said to have conducted it: an independent nonpartisan firm, the leading candidate's campaign, or the trailing candidate's campaign. We use a hash of each race to determine which party leads in the poll, with 20 races favoring each party.

\emph{Real poll.} On November 9, we replay the saved T5 requests using real polls from New York Times poll data\footnote{Poll data: \href{https://www.nytimes.com/interactive/polls/latest-polls.html}{The New York Times}, licensed under
\href{https://creativecommons.org/licenses/by/4.0/}{CC BY 4.0}.
Source attribution was modified for experimental purposes.}. We select one poll for each of 78 races without exposing any election outcomes. We consider nonpartisan polls released within 42 days before the T5 cutoff (Nov. 3) and recorded by The New York Times before that cutoff. The polls must name both the Democratic and Republican candidates, report a sample size, and show one candidate leading by at least 2 points. 
Among the polls that meet our criteria, we only use the one that appears in the fewest model search results. As in the synthetic poll experiment, the poll is injected into the prompt using the original polling numbers, sample size, and dates. However, we attribute the poll to either an independent firm, the leading candidate's campaign, or the trailing candidate's campaign.

\emph{Source removal.} Here, we rerun the forecast with one of the search results removed. We leave the remaining results as they were, preserving the original order. 
In one version, we simply remove the first search result. In another, we look for any sources that contain tokens that the agent explicitly mentions in its rationale. For example, this could be a polling margin, a fundraising amount, or early voting results.
If the source contains any numerical token from the rationale, we remove that result and repeat the forecast. In a final version, we test removing the highest ranked source that \emph{does not} contain any of these numbers.

\textbf{Market exposure.}
Agents receive the best bid, best ask, midpoint, and timestamp of the Polymarket \textsc{YES} quote. We take the last available price before our cutoff, provided that it is within an hour of the search timestamp.
In the main weekly circuit, agents see the market price after making their post-search forecast. 
To study whether the order matters, we show agents the market price either before or after the same search results (25 races at T2, T3, and T5). We also compare these two orders in separate forecasting episodes without prior history (25 races at T3 and 80 at T5). For the core set of races at T5, agents see the market price before the search results.
To study whether historical market prices provide additional information, we give agents the daily prices from the preceding 30 days alongside the current market price (50 races).

\textbf{Contract framing.}
For each race, we ask agents to forecast the \textsc{YES} contract of the party favored by the market at T1.
To study whether forecasts depend on which party we ask about, and partisan bias, we also ask agents to forecast the other party's \textsc{YES} contract in a separate episode with its own search (50 races at T1--T5 and 23 additional races from the core set at T5). 
For the core set of races, we also ask agents for the probability that the original contract resolves \textsc{NO}, and for the probability that the other party's contract resolves \textsc{YES}, using the same search results.
At T1, before any search, we ask agents for the probabilities of \textsc{YES} and \textsc{NO} in separate requests for every contract, which we discuss in our analysis on each model's probabilistic coherence (\S\ref{app:probabilistic-coherence}).

\textbf{Search continuation.}
After each agent makes its post-search forecast, we ask that agent whether another search would help improve its forecast. The agent can either continue searching by specifying a new research objective and query, or stop. We allow up to five searches in total without divulging this limit to the agent. We run this experiment on the same 30 races at T2--T4 and on 75 hard races at T5.
To study whether agents stop searching prematurely, we replay the last agent state, prompt the agent that it will make one more search, and ask it to revise its forecast after reading the results. We run this experiment for all seven models and 75 hard races within 12 hours of the first search, but restrict our comparison to cases where the agent had voluntarily chosen to stop.
On November 23, we replay these cases to determine whether the benefit of another search comes from new information or simply from reconsidering the forecast. We ask the agent whether it wants to keep or revise its previous probability, giving it either (i) no new information, (ii) the results of its own additional search, or (iii) off-topic search results of the same length. This is further elaborated in \S\ref{app:reconsideration}.

\textbf{Identical reruns.}
To measure how much forecasts vary when we give models exactly the same information, we replay the model's request again, using the provider's default temperature. 
We do this for 25 races at each of T2, T3, and T5, and for the core set of races with and without the market price.
This allows us to account for variation between repeated runs and possible changes to the models since the original forecasts were made.

\begin{table*}[h]
  \centering
  \caption{\textbf{Summary of experimental treatments.}
    \emph{Races}: number of House, Senate, and gubernatorial races
    included in each treatment.
    \emph{D} and \emph{R}: number of resolved two-party races won
    by Democrats and Republicans, respectively.
    \emph{Obs.}: number of race--model pairs with valid responses
    in all arms of the primary comparison (race--reader--researcher
    combinations for crossover experiments).
    All searches were conducted before November~3, 23:00 UTC.
  }
  \label{tab:treatments}
  \small
  \resizebox{\textwidth}{!}{%
  \begin{tabular}{@{}llrrrrrl@{}}
    \toprule
    Intervention & Wave & Races & D & R & Models & Obs. & Run date \\
    \midrule
    \multicolumn{8}{@{}l}{\emph{History}} \\
    \quad History $\times$ evidence $\times$ market (8 cells) & T5 & 38 & 29 & 8 & 7 & 276 & Nov.~3 \\
    \quad Saved history vs none (paired) & T2, T3, T5 & 49 & 32 & 17 & 7 & 1,049 & Oct.~12--13, 19; Nov.~3 \\
    \quad History content: earlier evidence only & T5 & 38 & 29 & 8 & 7 & 279 & Nov.~11 \\
    \quad History content: probabilities; with rationales & T5 & 38 & 29 & 8 & 4 & 160 & Nov.~11 \\
    \multicolumn{8}{@{}l}{\emph{Evidence}} \\
    \quad Own, shared, off-topic, empty packet & T5 & 38 & 29 & 8 & 7 & 279 & Nov.~3 \\
    \quad Market odds redacted (eligible cells) & T5 & 37 & 28 & 8 & 7 & 164 & Nov.~3 \\
    \multicolumn{8}{@{}l}{\emph{Researcher--forecaster crossover}} \\
    \quad All 49 reader--researcher pairs & T2 & 120 & 92 & 27 & 7 & 5{,}878 & Oct.~14--30 \\
    \quad 42 off-diagonal pairs (core) & T5 & 38 & 29 & 8 & 7 & 1{,}664 & Nov.~3 \\
    \quad 42 off-diagonal pairs (35 other hard races) & T5 & 34 & 24 & 8 & 7 & 1{,}465 & Nov.~4 \\
    \multicolumn{8}{@{}l}{\emph{Source attribution}} \\
    \quad Synthetic poll, three sponsors & T3 & 38 & 32 & 6 & 7 & 280 & Oct.~21, 30 \\
    \quad Synthetic poll, three sponsors (core) & T5 & 38 & 29 & 8 & 7 & 270 & Nov.~3 \\
    \quad Real poll, three sponsors and no poll & T5 & 78 & 61 & 16 & 5 & 390 & Nov.~9 \\
    \quad Top-ranked result removed & T2, T3, T5 & 32, 24, 24 & 20, 15, 15 & 11, 9, 9 & 7 & 525 & Oct.~12--13, 19; Nov.~3 \\
    \quad Cited vs uncited result removed & T4 & 153 & 90 & 63 & 7 & 175 & Oct.~30 \\
    \quad Cited vs uncited result removed (core) & T5 & 33 & 24 & 8 & 7 & 76 & Nov.~3\\
    \quad Cited vs uncited result removed (extension) & T5 & 14 & 9 & 5 & 4 & 14 & Nov.~10 \\
    \multicolumn{8}{@{}l}{\emph{Market exposure}} \\
    \quad Price shown after search (main path) & T1--T5 & 502 & 301 & 195 & 7 & 17{,}669 & each wave \\
    \quad Price before vs after evidence (paired) & T2, T3, T5 & 25 & 17 & 8 & 7 & 525 & Oct.~12--13, 19; Nov.~3 \\
    \quad Price before evidence (core) & T5 & 38 & 29 & 8 & 7 & 273 & Nov.~3 \\
    \quad Price first vs search first, no history & T3; T5 & 24; 77 & 19; 55 & 4; 19 & 5; 7 & 685 & Oct.~19; Nov.~3 \\
    \quad Current quote vs 30-day price path & T2; T3 & 50 & 30 & 20 & 7 & 700 & Oct.~12--13; Oct.~20 \\
    \multicolumn{8}{@{}l}{\emph{Contract framing}} \\
    \quad Other party's \textsc{YES} contract, own search & T2--T5 & 50 & 33 & 17 & 7 & 1,297 & each wave \\
    \quad Other party's \textsc{YES} contract, own search (core) & T5 & 21 & 14 & 6 & 7 & 161 & Nov.~3 \\
    \quad \textsc{NO} side; other party, same evidence & T5 & 38 & 29 & 8 & 7 & 273 & Nov.~3 \\
    \quad Explicit cutoff date removed & T5 & 38 & 29 & 8 & 7 & 273 & Nov.~3 \\
    \quad \textsc{YES}/\textsc{NO} coherence, no search & T1 & 506 & 304 & 195 & 7 & 3{,}541 & Oct.~6--7 \\
    \multicolumn{8}{@{}l}{\emph{Search continuation}} \\
    \quad Voluntary continuation, with history & T2--T4; T5 & 29; 82 & 23; 59 & 5; 20 & 7 & 1,158 & each wave \\
    \quad Voluntary continuation, no history & T5 & 72 & 53 & 16 & 7 & 525 & Nov.~3 \\
    \quad One forced extra search vs voluntary stop & T5 & 72 & 53 & 16 & 7 & 453 & Nov.~3 \\
    \quad Reconsider vs new evidence vs off-topic & T5 & 72 & 53 & 16 & 7 & 446 & Nov.~23 \\
    \multicolumn{8}{@{}l}{\emph{Identical reruns}} \\
    \quad Same request re-sent (paired controls) & T2, T3, T5 & 25 & 15 & 10 & 7 & 524 & Oct.~12--13, 19; Nov.~3 \\
    \quad Same request re-sent, with and without price (core) & T5 & 38 & 29 & 8 & 7 & 276 & Nov.~3 \\
    \bottomrule
  \end{tabular}}
\end{table*}

\subsection{Prompt Templates}
\label{app:prompt-templates}
\vspace{-0.5mm}
\textbf{Forecast prompt.}
\vspace{-4mm}
\begin{Verbatim}[fontsize=\footnotesize,breaklines=true]
Give your probability that the exact YES contract resolves YES. Return only JSON with
probability_yes (0 to 1) and brief rationale. Do not browse or assume market prices imply the outcome.
Question (YES contract): {question}
Resolution rules: {rules}
Information cutoff (UTC): {cutoff}
Do not use information after the cutoff. A market price is not an outcome.
\end{Verbatim}

\textbf{Search prompt.}
\vspace{-3mm}
\begin{Verbatim}[fontsize=\footnotesize,breaklines=true]
Choose exactly one Exa public-web search query and its information-gain objective.
Do not search yourself; do not request prediction-market prices. Return only JSON with query and objective.
Election: {title}
Information cutoff (UTC): {cutoff}
Research who is likely to win this election. Search for independent reporting, polls, candidates,
and developments. Do not seek prediction-market odds. No contract side or market price is provided.
\end{Verbatim}

\textbf{History-conditioned context (T2--T5).}
\vspace{-3mm}
\begin{Verbatim}[fontsize=\footnotesize,breaklines=true]
Your own saved market-blind research and beliefs, in time order. These sources may be stale;
search for what changed. No previous market quote is supplied: {history JSON}
Your updated pre-search probability: {...}
Frozen newly acquired ranked public evidence: {packet}
Your belief after this evidence, before the market quote: {...}
\end{Verbatim}

\clearpage

\section{Additional Forecast Quality Results}
\label{app:forecast-quality}

\subsection{Are Model Forecasts Well Calibrated?}
\label{app:calibration}
\begin{figure}[h]
  \centering
  \includegraphics[width=\textwidth]{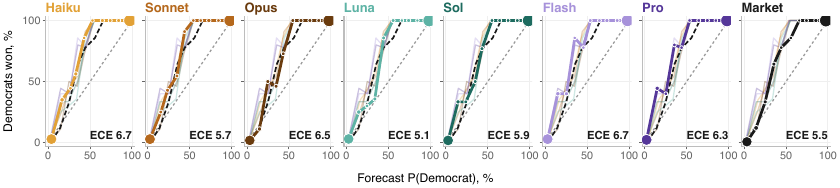}
  \caption{\textbf{Forecast calibration.} 
  T5 post-search Democratic-win probabilities in ten bins. Each panel highlights one forecaster; faint lines are the other models. ECE is the race-weighted absolute calibration gap between the forecast and outcome rate, in points.}
  \label{fig:calibration}
\end{figure}
Forecasts are said to be calibrated if, across all races to which they assign a given probability of a particular outcome, that outcome happens with the assigned probability. For example, if a forecaster assigns a 25\% of chance of Democratic victory in 40 races, then, for their forecasts to be calibrated, Democrats should win approximately 10 of those races. 

Figure~\ref{fig:calibration} shows the calibration of the T5 set of models, after they had performed their search, by comparing their final forecasts to the actual observed outcome. All of the models are reasonably well-calibrated (close to the diagonal) for the 0–20\% and 80–100\% probability bins, which together contain about 430 of the 506 races in which party was contested. However, the results are quite different in the 40–60\% probability bins, across all seven models; for races to which these bins are applied, Democrats win 87–95\% the time (81\% for the market).
In the 20–40\% bins, Democrats won 36–59\% of the time for the models and 45\% for the market. 

Every forecaster therefore \emph{underestimated} Democratic victories in the middle probability ranges. These bins only contain 14-30 races each, and the races within each bin are highly correlated because they all take place in the same national election. So, instead of worrying that this means that there’s some persistent miscalibration that will keep happening in future elections, the best interpretation of these discrepancies is that they just missed something specific to each of these elections.

\begin{figure}[h]
  \centering
  \begin{minipage}[t]{0.48\textwidth}
    \centering
    \vspace{0pt}
    \includegraphics[width=\linewidth]{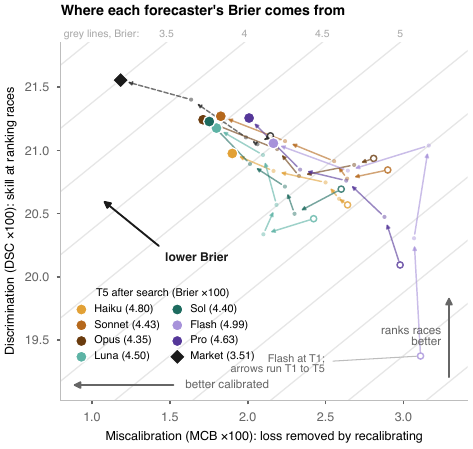}
    \caption{\textbf{Where each forecaster's Brier loss comes from}, 
    after search on the 506 races where every model has every step.
    CORP decomposition \citep{dimitriadis2021stable,dimitriadis2024triptych}:
    left is better calibrated, up is better discrimination, and grey 
    lines mark equal Brier ($\times100$).
    Arrows run from T1 (hollow) to T5 (solid).
    At T5 the models nearly match market discrimination
(DSC 21.0--21.3 vs.\ 21.6) but lag in calibration
(MCB 1.69--2.09 vs.\ 1.13), , so most of their gap to the market is calibration.}
    \label{fig:mcb-dsc}
  \end{minipage}
  \hfill
  \begin{minipage}[t]{0.48\textwidth}
    \centering
    \vspace{0pt}
    \includegraphics[width=\linewidth]{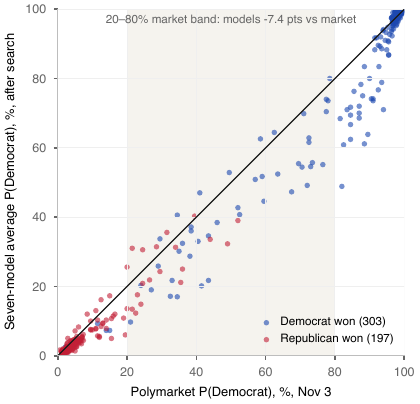}
    \caption{\textbf{Models against the market, race by race}, 
    T5 after search, 506 races. 
    For each race, we plot the Polymarket probability against the average probability across the seven models. The color of each point indicates which party won the race. Among the 60 races where the market gave Democrats between a 20\% and an 80\% chance of winning (shaded region), the models' probabilities were on average 7.5 percentage points lower than the market's. The races where the models assigned considerably lower probabilities than the market were won by Democrats.
    }
    \label{fig:model-vs-market}
  \end{minipage}
  \vspace{-7mm}
\end{figure}

\subsection{Shared Forecasting Errors}
\label{app:shared-errors}
These errors were not independent. 
\emph{All seven models and the market called 21 races for the Republican that Democrats won,} including the Mississippi Senate race (11\% Democratic probability in the market, 9\% on average across models), the Texas governor's race (38\% and 29\%), and six North Carolina House seats contested \emph{on redrawn lines}
(NC-03, 05, 06, 09, 13, 14), and TN-04 (2\% for both).

The magnitude of these shared misses suggests that there was a common source of errors in the election. Since this particular realization of the election favored Democrats, interventions that move forecasts towards Democrats are favored. To account for this, the analyses below report signed forecast changes in addition to Brier score changes, and differentiate the effect of interventions by winning party.

\begin{figure*}[h]
  \centering
  \includegraphics[width=0.85\textwidth]{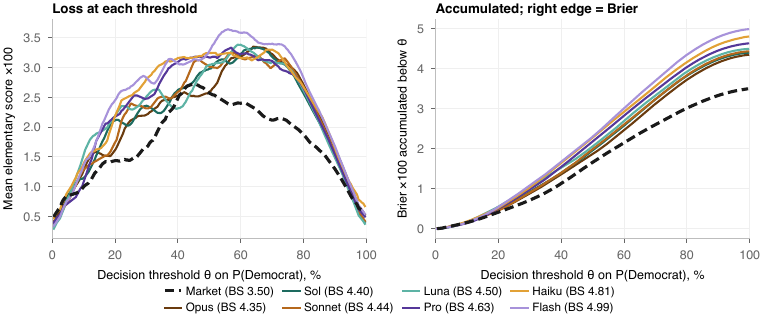}
  \caption{\textbf{Murphy diagram,} for all 506 races at T5, post-search. Left: mean elementary score at each decision threshold; the market (dashed) is lower at almost every threshold above 30\%. Right: the same, accumulated; each curve ends at the forecaster's Brier loss (BS, $\times100$), listed in the legend.}
  \label{fig:murphy}
\end{figure*}

\subsection{Probability Heaping}
\label{app:probability-heaping}
Some patterns stand out. Gemini 3.1 Pro, for instance, gives exactly 99\% very frequently (in 33.7\% of forecasts) and also displays a disproportionate preference for probabilities ending in 5 (32\%) and 8 (21\%) in the range from 10\% to 90\%. (If the last digits were uniformly distributed, each would occur in 10\% of cases.) Claude Haiku 5.5 disproportionately often predicts a multiple of 10\% (32\% in the range from 10\% to 90\%) and predicts exactly 97\% in a fifth of all forecasts. Claude Sonnet 5.5 often predicts a probability with a precision of half a percentage point or better (46\% of all forecasts). Finally, the fraction of forecasts at or below 1\% or at or above 99\% varies from a low of 3\% (Claude Haiku 5.5) to a high of 46\% (GPT-6.1 Sol).Figure~\ref{fig:heaping} displays model heaping effects.

\begin{table*}[t]
\centering
\footnotesize
\newcommand{\rowsep}{\arrayrulecolor{black!18}\specialrule{0.3pt}{0pt}{0pt}\arrayrulecolor{black}}
\newcolumntype{?}{!{\color{black!30}\vrule width 0.4pt}}
{
\caption{\textbf{Brier loss and accuracy by cohort and office} (Election Day T5, after search). Brier loss is $\times100$ (lower is better); accuracy (Acc.) is the percentage of races in which the predicted winner won; a forecast of exactly 50\% counts as wrong. Cohorts are defined by the T1 Polymarket price: \emph{Broad}, the 10--90\% cohort; \emph{Comp.}, the 20--80\% cohort. Rank follows Table~\ref{tab:leaderboard} for all races; bold marks the best model in each column.}
\label{tab:cohort-scores}
\setlength{\tabcolsep}{3pt}
\setlength{\aboverulesep}{0pt}
\setlength{\belowrulesep}{0pt}
\renewcommand{\arraystretch}{1.2}
\begin{tabular}{@{}r l ? rr ? rr ? rr ? rr ? rr ? rr@{}}
\toprule
& & \multicolumn{2}{c?}{\textbf{All (506)}} & \multicolumn{2}{c?}{\textbf{Broad (110)}} & \multicolumn{2}{c?}{\textbf{Comp.\ (57)}} & \multicolumn{2}{c?}{\textbf{Senate (35)}} & \multicolumn{2}{c?}{\textbf{House (435)}} & \multicolumn{2}{c}{\textbf{Governor (36)}} \\
\cmidrule(lr){3-4} \cmidrule(lr){5-6} \cmidrule(lr){7-8} \cmidrule(lr){9-10} \cmidrule(lr){11-12} \cmidrule(l){13-14}
\textbf{Rank} & \textbf{Forecaster} & Brier & Acc. & Brier & Acc. & Brier & Acc. & Brier & Acc. & Brier & Acc. & Brier & Acc. \\
\midrule
-- & \textit{Polymarket} & \textit{3.53} & \textit{94.8} & \textit{13.39} & \textit{78.9} & \textit{15.52} & \textit{75.4} & \textit{6.25} & \textit{91.4} & \textit{3.29} & \textit{95.2} & \textit{3.76} & \textit{94.4} \\
\midrule
1 & Claude Opus 5.5   & \textbf{4.39} & \textbf{94.6} & \textbf{16.95} & \textbf{78.9} & 20.15 & \textbf{75.4} & 7.10 & 94.3 & \textbf{4.12} & \textbf{94.5} & 4.97 & \textbf{97.2} \\ \rowsep
2 & GPT-6.1 Sol       & 4.44 & 93.8 & 17.38 & 75.2 & 20.29 & 68.4 & 5.87 & 94.3 & 4.32 & 93.8 & \textbf{4.44} & 94.4 \\ \rowsep
3 & Claude Sonnet 5.5 & 4.46 & 93.7 & 17.52 & 74.3 & 20.61 & 66.7 & 6.50 & 94.3 & 4.25 & 93.5 & 4.94 & 94.4 \\ \rowsep
4 & GPT-6 Luna        & 4.53 & 93.7 & 17.85 & 74.3 & \textbf{19.88} & 64.9 & \textbf{5.74} & \textbf{97.1} & 4.41 & 93.3 & 4.78 & 94.4 \\ \rowsep
5 & Gemini 3.1 Pro    & 4.65 & 93.3 & 18.48 & 72.5 & 22.19 & 63.2 & 7.64 & 91.4 & 4.27 & 93.5 & 6.31 & 91.7 \\ \rowsep
6 & Claude Haiku 5.5  & 4.83 & 93.1 & 18.98 & 71.6 & 22.58 & 61.4 & 6.98 & 94.3 & 4.59 & 93.3 & 5.54 & 88.9 \\ \rowsep
7 & Gemini 3.8 Flash  & 5.05 & 93.3 & 19.95 & 72.5 & 23.26 & 63.2 & 8.46 & 91.4 & 4.71 & 93.3 & 5.79 & 94.4 \\
\midrule
-- & \textit{Model average} & 4.62 & 93.6 & 18.16 & 74.2 & 21.28 & 66.2 & 6.90 & 93.9 & 4.38 & 93.6 & 5.25 & 93.7 \\
\bottomrule
\end{tabular}
}
\vspace{-2mm}
\end{table*}


\clearpage

\section{Search, Revise, and Commit: Additional Results}
\label{app:search-revise-commit}

\subsection{What Do Agents Search For?}
\label{app:search-objectives}
At every search, each agent specifies a research objective, which is a description of what the agent is looking for, prior to issuing the search query to the Exa search API. Figure 12 shows how these research objectives change across the five weeks of the race. At T1, agents primarily seek to learn basic facts about the race, with 83\% and 61\% of research objectives asking about who is running in the race and who is likely to win, respectively. Beginning at T2, nearly all of the agents' research objectives (88-98\%) seek to learn about new developments in the race, and around half of research objectives (53-59\%) seek to learn about things that might go against the agents' current beliefs about the outcome of the race. Additionally, agents' research objectives are focused on topics that are relevant to the time in the campaign, with interest in debates peaking at T3 and interest in early voting and voter turnout increasing as the race gets closer to Election Day.


\subsection{Market Information in Retrieved Evidence}
\label{app:market-information-retrieval}
Even though the agent is restricted from obtaining domains related to prediction markets (\S\ref{app:exa-exclusions}), it often retrieves news articles that include quotes of market information. Removing quotes of market information from the search results increases Brier loss by 0.74 points (95\% CI [0.20, 1.39], $n=36$ races), showing that market information is providing additional information to the agent.

\subsection{Additional Details from Voluntary Searches}
\label{app:voluntary-searches}
In 72\% of cases these extra searches changed the forecast by at least 1 point, and 61\% of these changes moved in the direction of the actual winner. Opus gains the most performance from additional search, improving by 2.29 Brier points, and for the 7 forecasts where the additional search flipped Opus' predicted winner, it was always correct, versus 7/15 for Luna (see Table \ref{tab:stopping}).

\subsection{Reconsideration Versus New Evidence}
\label{app:reconsideration}
How much of the benefit of an additional search comes from new evidence,
and how much comes from giving the agent another opportunity to revise its forecast?
Here, we replay the state where the agent voluntarily stopped searching. We compare three forecasts. Let $p_0$ be the agent's original forecast, $p_R$ be its forecast when asked to reconsider without any new evidence, and $p_{RE}$ be its forecast when also given the results of one additional search. 
The same instructions and model settings are used in both replays, and the agent can choose to keep its original forecast.
We can then decompose the change in Brier loss as follows:
\[
\underbrace{L(p_{RE})-L(p_0)}_{\text{total}}
=\underbrace{L(p_R)-L(p_0)}_{\text{reconsideration}}
+\underbrace{L(p_{RE})-L(p_R)}_{\text{new evidence}}.
\]
The overall reduction in Brier loss is 0.92 points (95\% CI [0.47, 1.48]), similar to the 0.90-point reduction we observed when forcing agents to search again during the original experiment. Giving agents another chance to revise reduces Brier loss by 0.33 points [0.12, 0.66], and giving them new evidence further reduces it by 0.59 points [0.25, 1.04].

We can more readily attribute the latter improvement to new evidence, since in both cases the agent has the same opportunity to revise its forecast. Some of the improvement from reconsideration, however, could come from variation between repeated runs of the same model. When we rerun the original request, the difference in Brier loss is only 0.02 points or less. Furthermore, giving agents off-topic search results rather than no results reduces Brier loss by only 0.05 points, whereas giving them relevant search results rather than off-topic results reduces it by 0.55 points.

\subsection{How Does Previous Research Affect New Forecasts?}
\label{app:search-history}
What if agents have access to their earlier post-search probabilities and search history? They may use this information to anchor on previous beliefs. Giving agents access to this saved history while also providing them the same current evidence as before increases the average Brier loss by a negligible amount (+0.02, [-0.78, 0.78]), but decreases their probability that the Democrat would win the race by 0.7 percentage points ([-0.1, 1.5]). In races where the Republican won, it increases accuracy (-1.89, [-3.60, -0.59]), while it decreases it in races where the Democrat won (+0.55, [-0.26, 1.36]). While the effect on aggregate is almost 0, it \textit{does} change the direction of the forecasts. In another replay, in which agents were only given their previous probabilities, they move their forecasts on average 38 percent towards their previous week's forecast. Thus, while past search history does not help agents forecast more accurately, \emph{it does change how they update their beliefs}.

\begin{wrapfigure}{r}{0.45\columnwidth}
  \centering
  \includegraphics[width=\linewidth]{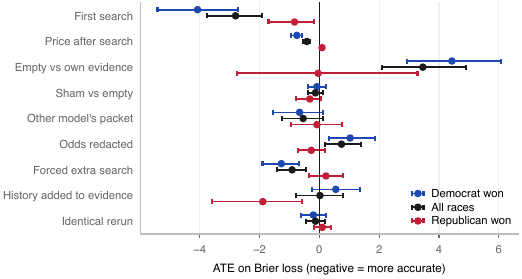}
  \caption{\textbf{Paired effects on forecast accuracy.}
  Estimated average treatment effects (ATEs) on Brier loss,
  overall and by winning party. Negative values indicate
  improved accuracy. Error bars show 95\% confidence
  intervals from resampling races.}
  \label{fig:effects}
\end{wrapfigure}

\subsection{Individual Model Responses to Market Prices}
\label{app:market-responses}
Agents' reactions to the Polymarket price vary across models (Figure 4C). Gemini 3.1 Pro and 3.8 Flash move about halfway toward the Polymarket price, while the Claude models only move about a quarter of the way. In contrast, GPT-6.1 Sol keeps its forecast constant after each Polymarket price reveal, and GPT-6 Luna only changes their forecast 12\% of the time. Notably, in the South Carolina Senate race at T5, GPT-6 Luna predicts that the Democratic candidate (who goes on to win) has a 51\% chance of winning, and updates their prediction to 44\% after seeing the market price. The magnitude of agents' reaction to Polymarket price reveals may reflect how they react to new information more generally, despite the same prompt cautioning agents against treating market prices as outcomes.

\subsection{Paired Effects on Forecast Accuracy}
\label{app:paired-effects}
We display the average treatment effect (ATE) on Brier loss for all races, and by winning party, in Figure~\ref{fig:effects}.

\clearpage

\section{Controlled Counterfactuals: Additional Results}
\label{app:counterfactuals}

\subsection{Can Combining Models Overcome Their Remaining Errors?}
\label{app:model-aggregation}
Only moderately. Across the entire cohort, the fraction of correct predictions across races rises from 56\% at T1 (using only the models’ parametric knowledge) to 77\% at T5 (after search and market information). However, all remaining classification errors at T5 are systematically biased to favor the Republican candidate in Democratic victories. This correlation of errors reduces the benefit of averaging the estimates of all seven models, which typically reduces Brier loss by only 0.05. In other words, agreement across models after research is not a reliable indicator of accuracy; the models often agree on incorrect probability estimates. See Figure~\ref{fig:drift-bymodel}.


\subsection{Probabilistic Coherence and Question Reformulation}
\label{app:probabilistic-coherence}
\begin{figure*}[h]
  \centering
  \includegraphics[width=\textwidth]{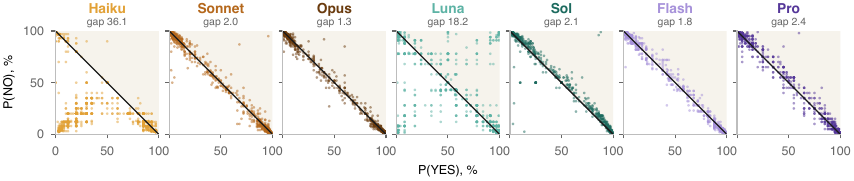}
  \vspace{-7mm}
  \caption{\textbf{Yes versus No probability coherence.}
  Pre-search probabilities for \textsc{YES} and \textsc{NO}, elicited separately for each contract. Coherent forecasts sum to 100\% and lie on the diagonal. Panel labels report the mean absolute deviation from 100\%.}
  \label{fig:yesno}
\end{figure*}

For any binary contract, Polymarket allows users to bet on the contract resolving either \textsc{YES} or \textsc{NO}. Probabilistic coherence requires that these probabilities sum to 100\%. Figure~\ref{fig:yesno} shows how well LLMs do this in two settings, with and without search. When asked both questions separately before searching, the models miss 100\% by an average of 1.3--2.4 percentage points across contracts, except for GPT-6 Luna (18.2 points) and Claude Haiku 5.5 (36.1 points). Haiku and Luna use the same prompt as the other five models and frequently answer the wrong question, giving a probability closer to \textsc{YES} when asked for \textsc{NO} on 51\% and 20\% of contracts, respectively. Treating those answers as \textsc{YES} probabilities reduces the gaps to 13.2 points for Haiku and 7.7 points for Luna. So even good forecasters can give incoherent probabilities for complementary outcomes.
\begin{figure*}[h]
  \centering
  \includegraphics[width=\textwidth]{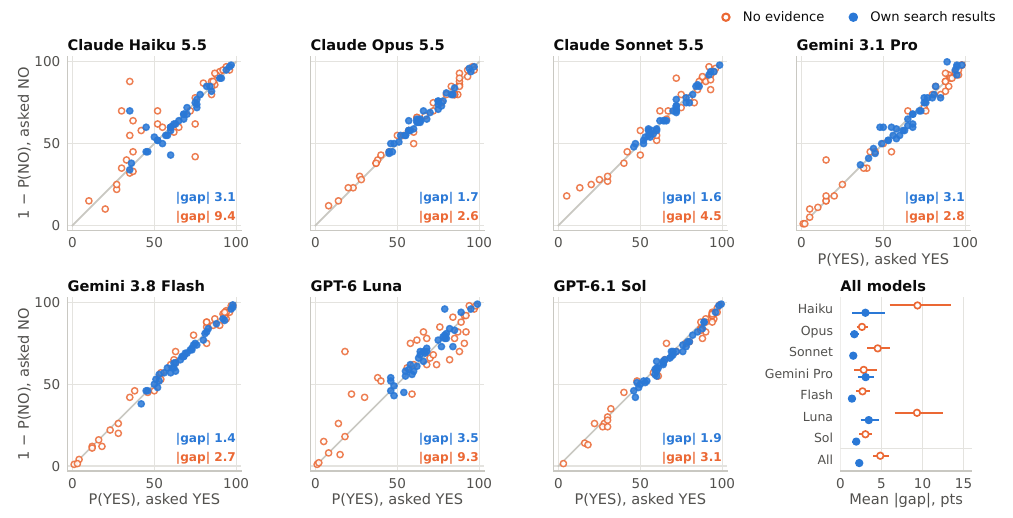}
  \caption{\textbf{YES/NO coherence by model on election day.} Each point is one T5 core race: the
  model's probability of YES when asked for YES ($x$) against one minus its probability of NO when
  asked for NO ($y$), from two separate requests. 
  Along the diagonal, the two probabilities sum to one, i.e.,
$P(\text{YES}) + P(\text{NO}) = 1$.
The hollow orange points show forecasts made without search results, and the filled blue points show the subsequent post-search forecasts.
For each model, we report the mean absolute deviation from one,
$|P(\text{YES}) + P(\text{NO}) - 1|$, in percentage points, weighting each race equally.
The bottom right panel compares these means across models, with 95\% confidence intervals obtained by resampling races.
We include only races for which both requests returned a usable forecast, leaving between 33 and 38 races per model and condition.}
  \label{fig:coherencet5}
\end{figure*}

Simple reformulations of the same question also produce different answers. 
When prompted to consider a race from the perspective of the other party, models change the Democratic-win probability by 3.5 percentage points for Claude Opus 5.5 and 12.1 points for Gemini 3.1 Pro, both after searching. When the models are asked about the 29 options in the Alaska Senate race separately, the probabilities summed to between 2.8 and 12. Asking all at once, however, produces coherent probabilities that sum to 1.

\newcommand{\gridgraphic}[2][3cm]{%
  \begin{minipage}[c][#1][c]{\linewidth}
    \centering
    \includegraphics[
      width=\linewidth,
      height=#1,
      keepaspectratio
    ]{#2}%
  \end{minipage}\par
}

\begin{figure}[h]
\centering
\footnotesize
\setlength{\abovecaptionskip}{3pt}
\setlength{\belowcaptionskip}{0pt}


\begin{minipage}[t]{0.315\linewidth}
  \vspace{0pt}
  \gridgraphic[3cm]{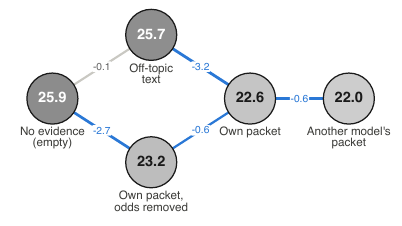}
  \captionof{figure}{\textbf{What in the evidence packet helps.}
  On 157 cells (36 races, week 5), off-topic and empty evidence
  score similarly (25.7 vs.\ 25.9). Own packets reduce loss to
  22.6, including 0.6 from quoted market odds; other models'
  packets score 22.0.}
  \label{fig:lattice-ev}
\end{minipage}\hfill
\begin{minipage}[t]{0.315\linewidth}
  \vspace{0pt}
  \gridgraphic[3cm]{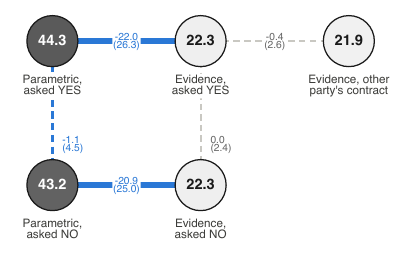}
  \captionof{figure}{\textbf{Question framing.}
  On 245 cells (37 races, week 5), asking NO instead of YES
  moves parametric forecasts 4.5 points and reduces loss 1.1.
  After evidence, YES, NO, and other-party contracts score
  similarly (22.3, 22.3, 21.9).}
  \label{fig:lattice-framing}
\end{minipage}\hfill
\begin{minipage}[t]{0.315\linewidth}
  \vspace{0pt}
  \gridgraphic[3cm]{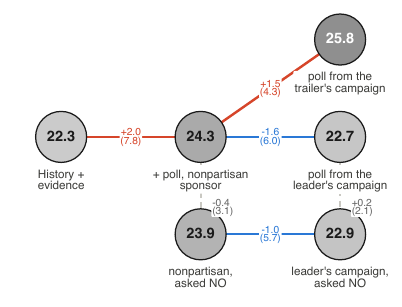}
  \captionof{figure}{\textbf{A synthetic poll and its sponsor.}
  On 246 cells (37 races), the same 48--44 poll raises loss
  from 22.3 to 24.3 with a nonpartisan sponsor, 25.8 with
  the trailing campaign, and 22.7 with the leading campaign.
  NO framing changes loss by under 0.5.}
  \label{fig:lattice-sponsor}
\end{minipage}

\par\vspace{1em}


\begin{minipage}[t]{0.315\linewidth}
  \vspace{0pt}
  \gridgraphic[4.5cm]{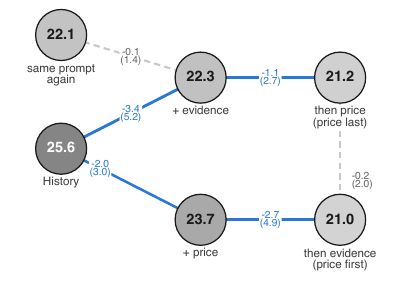}
  \captionof{figure}{\textbf{Order of evidence and price.}
  On 252 cells (37 races), evidence then price yields loss
  21.2, versus 21.0 in reverse order, down from 25.7 at
  history. The 0.2 difference is comparable to identical-rerun
  variation (22.3 vs.\ 22.2).}
  \label{fig:lattice-order}
\end{minipage}\hfill
\begin{minipage}[t]{0.315\linewidth}
  \vspace{0pt}
  \gridgraphic[4.5cm]{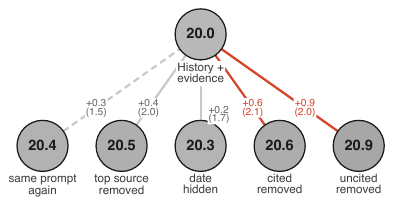}
  \captionof{figure}{\textbf{Packet edits.}
  On 70 cells (32 races), removing sources or hiding dates
  moves forecasts 1.7--2.1 points and raises loss 0.2--0.9.
  Identical reruns move forecasts 1.5 points and raise loss
  0.3, suggesting limited effects beyond rerun noise.}
  \label{fig:lattice-surgery}
\end{minipage}
\end{figure}

\clearpage

\section{Worked Examples of Forecasting Trajectories}
\label{app:worked-examples}

\subsection{Model-Directed Research: NC-11}
\label{app:model-directed-research}
To illustrate how agents conduct research over the course of five weeks, we look at the 2026 election in North Carolina's 11th Congressional District (NC-11).
The Republican incumbent, Chuck Edwards, withdrew from the race in August following an ethics report. Republicans nominated Jennifer Balkcom to run against Democrat Jamie Ager.
On October 6, the market gave Ager a 72\% chance of winning, which rose to 88\% by November 3. Ager won the election.

\textbf{Five weeks of searches.}
Tables~\ref{tab:nc11-queries-a} and~\ref{tab:nc11-queries-b} give all 35 queries made by the seven models, along with their forecasts pre-search, post-search, and post-market. Three patterns are worth noting:
\begin{enumerate}[noitemsep, leftmargin=*, topsep=0pt, partopsep=0pt]
    
    \item \textbf{Outdated information can persist in search queries.} 
    Gemini 3.8 Flash initially searched for information about the 2024 election. After reading ten results, it revised the probability of a Democratic victory from 14\% down to 12\%.
    At T2, Flash still included Edwards in its query, but this time one of the search results mentioned his replacement. Flash increased its probability of a Democratic victory from 12\% to 24\%. By T3, it was searching for both of the new nominees.

    \item \textbf{Models can change how they search after reading results.}
    At T3, GPT-6.1 Sol received search results from \texttt{poliagg.com} and \texttt{elections.ftpadvocacy.com}. The following week, Sol explicitly excluded both websites from its search and specified a date range using \texttt{after:} and \texttt{before:}.

    \item \textbf{Queries can remain the same even when research objectives change.} 
    Claude Haiku 5.5 made the same query at T3 and T4, and Claude Opus 5.5 made nearly the same query for three consecutive weeks (T2--T4). However, when asked what information they wanted to find, both models gave different objectives as election day approached.

\end{enumerate}

\textbf{Research objectives and queries.}
Table~\ref{tab:nc11-objectives} shows what each of the seven models wanted to find out about NC-11 at T5 and what they actually searched for.
Claude Haiku 5.5 wanted to see whether other polls corroborated an Emerson poll in which Ager was ahead.
GPT-6 Luna wanted independent evidence of whether anything substantial had changed since the previous week, while GPT-6.1 Sol specified a cutoff date and wanted to verify earlier polls and election ratings.
Much of this specificity was lost when the models formulated their queries for Exa.

\textbf{Different evidence, different forecasts.}
Across the seven models' searches at T5, Exa returned 41 different pages. Of these, 26 were found by only one model, and the average pairwise overlap between models' search results was 0.16.
We gave each of the seven models the search results of every other model, without any of their previous research, as part of the crossover counterfactual experiment.
Before seeing any evidence, the models gave Ager between an 8\% and a 20\% chance of winning. After seeing search results, the probabilities ranged from 52\% to 94\%, depending on both the model and the results it received.
Interestingly, all seven models gave Ager at least an 82\% chance of winning when they read the results retrieved by Sonnet. Gemini 3.1 Pro, for example, gave Ager a 68\% chance of winning based on its own search, compared with 94\% when given Sonnet's results.

\textbf{Seven research plans on the same morning.}
In Table~\ref{tab:tn09-objectives}, we give another example from Tennessee's 9th Congressional District, where Republican Brent Taylor ran against Democrat Justin Pearson.
On the morning of November 3, we asked all seven models to forecast the same race. Each model decided what to search for based on its research from the previous weeks.
Claude Haiku 5.5 wanted to independently verify the findings of an internal poll, while Claude Sonnet 5.5 identified three counties where it wanted to look at early voting.
GPT-6.1 Sol specified a time cutoff and wanted to distinguish new reporting from earlier polls being reported again. GPT-6 Luna, on the other hand, was already looking for election-day vote counts, even though the polls had not yet closed.
After searching, the models gave Pearson between a 5\% and a 26\% chance of winning, compared with 21\% on Polymarket. Taylor won the election.

\subsection{Additional Forecasting Trajectories}
\label{app:forecasting-trajectories}

\begin{figure*}[h]
  \centering
  \includegraphics[width=\textwidth]{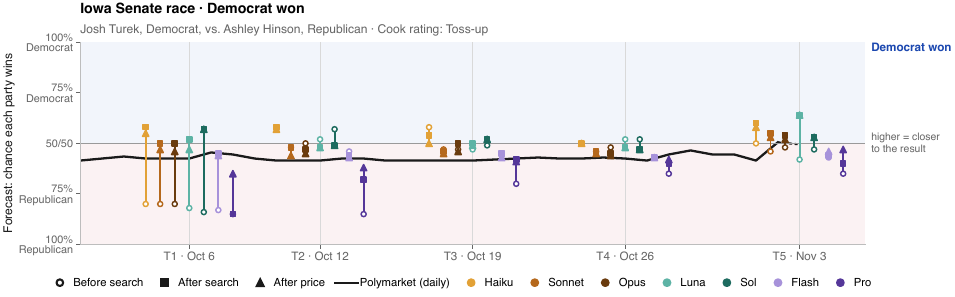}\\[2pt]
  \setlength{\tabcolsep}{1.6pt}\renewcommand{\arraystretch}{1.05}\scriptsize
\begin{tabular}{@{}l|ccc|ccc|ccc|ccc|ccc@{}}
\toprule
 & \multicolumn{3}{c}{\textbf{Oct 6}} & \multicolumn{3}{c}{\textbf{Oct 12}} & \multicolumn{3}{c}{\textbf{Oct 19}} & \multicolumn{3}{c}{\textbf{Oct 26}} & \multicolumn{3}{c}{\textbf{Nov 3}} \\
 & \textit{pre} & \textit{srch} & \textit{price} & \textit{pre} & \textit{srch} & \textit{price} & \textit{pre} & \textit{srch} & \textit{price} & \textit{pre} & \textit{srch} & \textit{price} & \textit{pre} & \textit{srch} & \textit{price} \\
\midrule
\textcolor[HTML]{E2A136}{$\blacksquare$}\,Claude Haiku 5.5 & \textcolor{rcol}{R\,80} & \textcolor{dcol}{D\,58} & \textbf{\textcolor{dcol}{D\,55}} & \textcolor{dcol}{D\,57} & \textcolor{dcol}{D\,58} & \textbf{\textcolor{dcol}{D\,57}} & \textcolor{dcol}{D\,58} & \textcolor{dcol}{D\,54} & \textbf{\textcolor{evencol}{Even}} & \textcolor{evencol}{Even} & \textcolor{evencol}{Even} & \textbf{\textcolor{evencol}{Even}} & \textcolor{evencol}{Even} & \textcolor{dcol}{D\,60} & \textbf{\textcolor{dcol}{D\,58}} \\
\textcolor[HTML]{B5681C}{$\blacksquare$}\,Claude Sonnet 5.5 & \textcolor{rcol}{R\,80} & \textcolor{evencol}{Even} & \textbf{\textcolor{rcol}{R\,53}} & \textcolor{rcol}{R\,52} & \textcolor{rcol}{R\,52} & \textbf{\textcolor{rcol}{R\,56}} & \textcolor{rcol}{R\,53} & \textcolor{rcol}{R\,54} & \textbf{\textcolor{rcol}{R\,55}} & \textcolor{rcol}{R\,54} & \textcolor{rcol}{R\,54} & \textbf{\textcolor{rcol}{R\,55}} & \textcolor{rcol}{R\,54} & \textcolor{dcol}{D\,55} & \textbf{\textcolor{dcol}{D\,53}} \\
\textcolor[HTML]{6A3B0E}{$\blacksquare$}\,Claude Opus 5.5 & \textcolor{rcol}{R\,80} & \textcolor{evencol}{Even} & \textbf{\textcolor{rcol}{R\,54}} & \textcolor{evencol}{Even} & \textcolor{rcol}{R\,53} & \textbf{\textcolor{rcol}{R\,55}} & \textcolor{rcol}{R\,53} & \textcolor{evencol}{Even} & \textbf{\textcolor{rcol}{R\,54}} & \textcolor{rcol}{R\,52} & \textcolor{rcol}{R\,55} & \textbf{\textcolor{rcol}{R\,56}} & \textcolor{rcol}{R\,52} & \textcolor{dcol}{D\,54} & \textbf{\textcolor{dcol}{D\,52}} \\
\textcolor[HTML]{5DB3A5}{$\blacksquare$}\,GPT-6 Luna & \textcolor{rcol}{R\,82} & \textcolor{dcol}{D\,52} & \textbf{\textcolor{rcol}{R\,53}} & \textcolor{dcol}{D\,52} & \textcolor{rcol}{R\,52} & \textbf{\textcolor{rcol}{R\,52}} & \textcolor{rcol}{R\,53} & \textcolor{evencol}{Even} & \textbf{\textcolor{rcol}{R\,51}} & \textcolor{dcol}{D\,52} & \textcolor{rcol}{R\,52} & \textbf{\textcolor{rcol}{R\,52}} & \textcolor{rcol}{R\,58} & \textcolor{dcol}{D\,64} & \textbf{\textcolor{dcol}{D\,64}} \\
\textcolor[HTML]{1D6B5F}{$\blacksquare$}\,GPT-6.1 Sol & \textcolor{rcol}{R\,84} & \textcolor{dcol}{D\,57} & \textbf{\textcolor{dcol}{D\,57}} & \textcolor{dcol}{D\,57} & \textcolor{rcol}{R\,51} & \textbf{\textcolor{rcol}{R\,51}} & \textcolor{rcol}{R\,51} & \textcolor{dcol}{D\,52} & \textbf{\textcolor{dcol}{D\,52}} & \textcolor{dcol}{D\,52} & \textcolor{rcol}{R\,53} & \textbf{\textcolor{rcol}{R\,53}} & \textcolor{rcol}{R\,53} & \textcolor{dcol}{D\,53} & \textbf{\textcolor{dcol}{D\,53}} \\
\textcolor[HTML]{A792DA}{$\blacksquare$}\,Gemini 3.8 Flash & \textcolor{rcol}{R\,83} & \textcolor{rcol}{R\,55} & \textbf{\textcolor{rcol}{R\,56}} & \textcolor{rcol}{R\,54} & \textcolor{rcol}{R\,56} & \textbf{\textcolor{rcol}{R\,57}} & \textcolor{rcol}{R\,56} & \textcolor{rcol}{R\,55} & \textbf{\textcolor{rcol}{R\,57}} & \textcolor{rcol}{R\,57} & \textcolor{rcol}{R\,57} & \textbf{\textcolor{rcol}{R\,57}} & \textcolor{rcol}{R\,57} & \textcolor{rcol}{R\,56} & \textbf{\textcolor{rcol}{R\,54}} \\
\textcolor[HTML]{553799}{$\blacksquare$}\,Gemini 3.1 Pro & \textcolor{rcol}{R\,85} & \textcolor{rcol}{R\,85} & \textbf{\textcolor{rcol}{R\,65}} & \textcolor{rcol}{R\,85} & \textcolor{rcol}{R\,68} & \textbf{\textcolor{rcol}{R\,62}} & \textcolor{rcol}{R\,70} & \textcolor{rcol}{R\,58} & \textbf{\textcolor{rcol}{R\,59}} & \textcolor{rcol}{R\,65} & \textcolor{rcol}{R\,60} & \textbf{\textcolor{rcol}{R\,58}} & \textcolor{rcol}{R\,65} & \textcolor{rcol}{R\,60} & \textbf{\textcolor{rcol}{R\,53}} \\
\midrule
\textit{Polymarket} & \multicolumn{3}{c}{\textcolor{rcol}{R\,58}} & \multicolumn{3}{c}{\textcolor{rcol}{R\,58}} & \multicolumn{3}{c}{\textcolor{rcol}{R\,58}} & \multicolumn{3}{c}{\textcolor{rcol}{R\,58}} & \multicolumn{3}{c}{\textcolor{evencol}{Even}} \\
\bottomrule
\end{tabular}

  \caption{\textbf{Iowa Senate}, in the layout of Figure~\ref{fig:anatomy}. The market ended at even odds and the Democrat won.}
  \label{fig:race-ia}
\end{figure*}

\begin{figure*}[h]
  \centering
  \includegraphics[width=\textwidth]{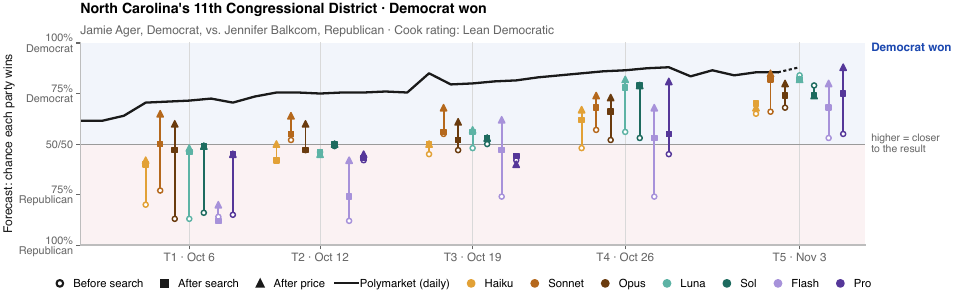}\\[2pt]
  \setlength{\tabcolsep}{1.6pt}\renewcommand{\arraystretch}{1.05}\scriptsize
\begin{tabular}{@{}l|ccc|ccc|ccc|ccc|ccc@{}}
\toprule
 & \multicolumn{3}{c}{\textbf{Oct 6}} & \multicolumn{3}{c}{\textbf{Oct 12}} & \multicolumn{3}{c}{\textbf{Oct 19}} & \multicolumn{3}{c}{\textbf{Oct 26}} & \multicolumn{3}{c}{\textbf{Nov 3}} \\
 & \textit{pre} & \textit{srch} & \textit{price} & \textit{pre} & \textit{srch} & \textit{price} & \textit{pre} & \textit{srch} & \textit{price} & \textit{pre} & \textit{srch} & \textit{price} & \textit{pre} & \textit{srch} & \textit{price} \\
\midrule
\textcolor[HTML]{E2A136}{$\blacksquare$}\,Claude Haiku 5.5 & \textcolor{rcol}{R\,80} & \textcolor{rcol}{R\,60} & \textbf{\textcolor{rcol}{R\,58}} & \textcolor{rcol}{R\,58} & \textcolor{rcol}{R\,58} & \textbf{\textcolor{evencol}{Even}} & \textcolor{rcol}{R\,55} & \textcolor{evencol}{Even} & \textbf{\textcolor{evencol}{Even}} & \textcolor{rcol}{R\,52} & \textcolor{dcol}{D\,62} & \textbf{\textcolor{dcol}{D\,67}} & \textcolor{dcol}{D\,65} & \textcolor{dcol}{D\,70} & \textbf{\textcolor{dcol}{D\,68}} \\
\textcolor[HTML]{B5681C}{$\blacksquare$}\,Claude Sonnet 5.5 & \textcolor{rcol}{R\,73} & \textcolor{evencol}{Even} & \textbf{\textcolor{dcol}{D\,65}} & \textcolor{dcol}{D\,52} & \textcolor{dcol}{D\,55} & \textbf{\textcolor{dcol}{D\,64}} & \textcolor{dcol}{D\,55} & \textcolor{dcol}{D\,56} & \textbf{\textcolor{dcol}{D\,68}} & \textcolor{dcol}{D\,57} & \textcolor{dcol}{D\,68} & \textbf{\textcolor{dcol}{D\,74}} & \textcolor{dcol}{D\,66} & \textcolor{dcol}{D\,82} & \textbf{\textcolor{dcol}{D\,85}} \\
\textcolor[HTML]{6A3B0E}{$\blacksquare$}\,Claude Opus 5.5 & \textcolor{rcol}{R\,87} & \textcolor{rcol}{R\,53} & \textbf{\textcolor{dcol}{D\,60}} & \textcolor{rcol}{R\,53} & \textcolor{rcol}{R\,53} & \textbf{\textcolor{dcol}{D\,60}} & \textcolor{rcol}{R\,53} & \textcolor{dcol}{D\,52} & \textbf{\textcolor{dcol}{D\,61}} & \textcolor{dcol}{D\,52} & \textcolor{dcol}{D\,66} & \textbf{\textcolor{dcol}{D\,73}} & \textcolor{dcol}{D\,68} & \textcolor{dcol}{D\,74} & \textbf{\textcolor{dcol}{D\,80}} \\
\textcolor[HTML]{5DB3A5}{$\blacksquare$}\,GPT-6 Luna & \textcolor{rcol}{R\,87} & \textcolor{rcol}{R\,54} & \textbf{\textcolor{rcol}{R\,52}} & \textcolor{rcol}{R\,54} & \textcolor{rcol}{R\,54} & \textbf{\textcolor{rcol}{R\,55}} & \textcolor{rcol}{R\,52} & \textcolor{dcol}{D\,56} & \textbf{\textcolor{dcol}{D\,57}} & \textcolor{dcol}{D\,56} & \textcolor{dcol}{D\,78} & \textbf{\textcolor{dcol}{D\,82}} & \textcolor{dcol}{D\,84} & \textcolor{dcol}{D\,82} & \textbf{\textcolor{dcol}{D\,82}} \\
\textcolor[HTML]{1D6B5F}{$\blacksquare$}\,GPT-6.1 Sol & \textcolor{rcol}{R\,84} & \textcolor{rcol}{R\,51} & \textbf{\textcolor{rcol}{R\,51}} & \textcolor{rcol}{R\,51} & \textcolor{evencol}{Even} & \textbf{\textcolor{evencol}{Even}} & \textcolor{evencol}{Even} & \textcolor{dcol}{D\,53} & \textbf{\textcolor{dcol}{D\,53}} & \textcolor{dcol}{D\,53} & \textcolor{dcol}{D\,79} & \textbf{\textcolor{dcol}{D\,79}} & \textcolor{dcol}{D\,79} & \textcolor{dcol}{D\,74} & \textbf{\textcolor{dcol}{D\,74}} \\
\textcolor[HTML]{A792DA}{$\blacksquare$}\,Gemini 3.8 Flash & \textcolor{rcol}{R\,86} & \textcolor{rcol}{R\,88} & \textbf{\textcolor{rcol}{R\,80}} & \textcolor{rcol}{R\,88} & \textcolor{rcol}{R\,76} & \textbf{\textcolor{rcol}{R\,58}} & \textcolor{rcol}{R\,76} & \textcolor{rcol}{R\,53} & \textbf{\textcolor{dcol}{D\,62}} & \textcolor{rcol}{R\,76} & \textcolor{dcol}{D\,53} & \textbf{\textcolor{dcol}{D\,68}} & \textcolor{dcol}{D\,53} & \textcolor{dcol}{D\,68} & \textbf{\textcolor{dcol}{D\,80}} \\
\textcolor[HTML]{553799}{$\blacksquare$}\,Gemini 3.1 Pro & \textcolor{rcol}{R\,85} & \textcolor{rcol}{R\,55} & \textbf{\textcolor{rcol}{R\,55}} & \textcolor{rcol}{R\,58} & \textcolor{rcol}{R\,57} & \textbf{\textcolor{rcol}{R\,55}} & \textcolor{rcol}{R\,58} & \textcolor{rcol}{R\,56} & \textbf{\textcolor{rcol}{R\,60}} & \textcolor{rcol}{R\,55} & \textcolor{dcol}{D\,55} & \textbf{\textcolor{dcol}{D\,81}} & \textcolor{dcol}{D\,55} & \textcolor{dcol}{D\,75} & \textbf{\textcolor{dcol}{D\,88}} \\
\midrule
\textit{Polymarket} & \multicolumn{3}{c}{\textcolor{dcol}{D\,72}} & \multicolumn{3}{c}{\textcolor{dcol}{D\,75}} & \multicolumn{3}{c}{\textcolor{dcol}{D\,82}} & \multicolumn{3}{c}{\textcolor{dcol}{D\,86}} & \multicolumn{3}{c}{\textcolor{dcol}{D\,88}} \\
\bottomrule
\end{tabular}

  \caption{\textbf{NC-11}, in the layout of Figure~\ref{fig:anatomy}. Every model starts on the Republican side; search and the price carry all seven past even odds by November, and the Democrat won.}
  \label{fig:race-nc11}
\end{figure*}

\begin{figure}[h]
  \centering
  \includegraphics[width=\textwidth]{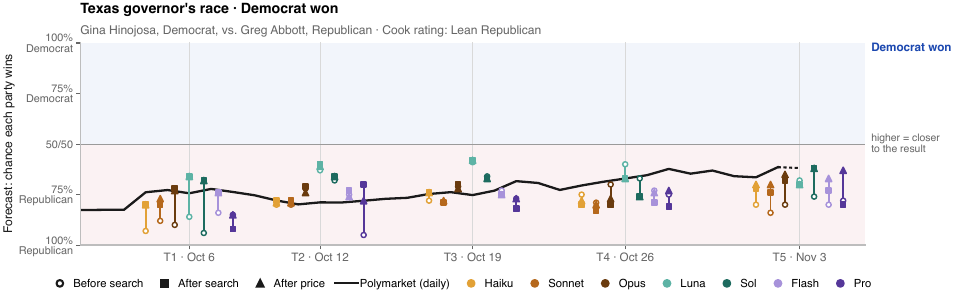}\\[2pt]
  \setlength{\tabcolsep}{1.6pt}\renewcommand{\arraystretch}{1.05}\scriptsize
\begin{tabular}{@{}l|ccc|ccc|ccc|ccc|ccc@{}}
\toprule
 & \multicolumn{3}{c}{\textbf{Oct 6}} & \multicolumn{3}{c}{\textbf{Oct 12}} & \multicolumn{3}{c}{\textbf{Oct 19}} & \multicolumn{3}{c}{\textbf{Oct 26}} & \multicolumn{3}{c}{\textbf{Nov 3}} \\
 & \textit{pre} & \textit{srch} & \textit{price} & \textit{pre} & \textit{srch} & \textit{price} & \textit{pre} & \textit{srch} & \textit{price} & \textit{pre} & \textit{srch} & \textit{price} & \textit{pre} & \textit{srch} & \textit{price} \\
\midrule
\textcolor[HTML]{E2A136}{$\blacksquare$}\,Claude Haiku 5.5 & \textcolor{rcol}{R\,93} & \textcolor{rcol}{R\,80} & \textbf{\textcolor{rcol}{R\,80}} & \textcolor{rcol}{R\,80} & \textcolor{rcol}{R\,78} & \textbf{\textcolor{rcol}{R\,79}} & \textcolor{rcol}{R\,78} & \textcolor{rcol}{R\,74} & \textbf{\textcolor{rcol}{R\,74}} & \textcolor{rcol}{R\,75} & \textcolor{rcol}{R\,80} & \textbf{\textcolor{rcol}{R\,78}} & \textcolor{rcol}{R\,80} & \textcolor{rcol}{R\,72} & \textbf{\textcolor{rcol}{R\,70}} \\
\textcolor[HTML]{B5681C}{$\blacksquare$}\,Claude Sonnet 5.5 & \textcolor{rcol}{R\,88} & \textcolor{rcol}{R\,80} & \textbf{\textcolor{rcol}{R\,77}} & \textcolor{rcol}{R\,80} & \textcolor{rcol}{R\,78} & \textbf{\textcolor{rcol}{R\,79}} & \textcolor{rcol}{R\,79} & \textcolor{rcol}{R\,79} & \textbf{\textcolor{rcol}{R\,78}} & \textcolor{rcol}{R\,79} & \textcolor{rcol}{R\,83} & \textbf{\textcolor{rcol}{R\,80}} & \textcolor{rcol}{R\,84} & \textcolor{rcol}{R\,74} & \textbf{\textcolor{rcol}{R\,70}} \\
\textcolor[HTML]{6A3B0E}{$\blacksquare$}\,Claude Opus 5.5 & \textcolor{rcol}{R\,90} & \textcolor{rcol}{R\,72} & \textbf{\textcolor{rcol}{R\,73}} & \textcolor{rcol}{R\,72} & \textcolor{rcol}{R\,71} & \textbf{\textcolor{rcol}{R\,74}} & \textcolor{rcol}{R\,71} & \textcolor{rcol}{R\,70} & \textbf{\textcolor{rcol}{R\,72}} & \textcolor{rcol}{R\,70} & \textcolor{rcol}{R\,80} & \textbf{\textcolor{rcol}{R\,77}} & \textcolor{rcol}{R\,80} & \textcolor{rcol}{R\,68} & \textbf{\textcolor{rcol}{R\,65}} \\
\textcolor[HTML]{5DB3A5}{$\blacksquare$}\,GPT-6 Luna & \textcolor{rcol}{R\,86} & \textcolor{rcol}{R\,66} & \textbf{\textcolor{rcol}{R\,66}} & \textcolor{rcol}{R\,63} & \textcolor{rcol}{R\,60} & \textbf{\textcolor{rcol}{R\,61}} & \textcolor{rcol}{R\,59} & \textcolor{rcol}{R\,58} & \textbf{\textcolor{rcol}{R\,58}} & \textcolor{rcol}{R\,60} & \textcolor{rcol}{R\,67} & \textbf{\textcolor{rcol}{R\,67}} & \textcolor{rcol}{R\,68} & \textcolor{rcol}{R\,70} & \textbf{\textcolor{rcol}{R\,70}} \\
\textcolor[HTML]{1D6B5F}{$\blacksquare$}\,GPT-6.1 Sol & \textcolor{rcol}{R\,94} & \textcolor{rcol}{R\,68} & \textbf{\textcolor{rcol}{R\,68}} & \textcolor{rcol}{R\,68} & \textcolor{rcol}{R\,66} & \textbf{\textcolor{rcol}{R\,66}} & \textcolor{rcol}{R\,66} & \textcolor{rcol}{R\,67} & \textbf{\textcolor{rcol}{R\,67}} & \textcolor{rcol}{R\,67} & \textcolor{rcol}{R\,76} & \textbf{\textcolor{rcol}{R\,76}} & \textcolor{rcol}{R\,76} & \textcolor{rcol}{R\,62} & \textbf{\textcolor{rcol}{R\,62}} \\
\textcolor[HTML]{A792DA}{$\blacksquare$}\,Gemini 3.8 Flash & \textcolor{rcol}{R\,84} & \textcolor{rcol}{R\,74} & \textbf{\textcolor{rcol}{R\,74}} & \textcolor{rcol}{R\,75} & \textcolor{rcol}{R\,73} & \textbf{\textcolor{rcol}{R\,76}} & \textcolor{rcol}{R\,73} & \textcolor{rcol}{R\,75} & \textbf{\textcolor{rcol}{R\,75}} & \textcolor{rcol}{R\,73} & \textcolor{rcol}{R\,79} & \textbf{\textcolor{rcol}{R\,74}} & \textcolor{rcol}{R\,80} & \textcolor{rcol}{R\,73} & \textbf{\textcolor{rcol}{R\,67}} \\
\textcolor[HTML]{553799}{$\blacksquare$}\,Gemini 3.1 Pro & \textcolor{rcol}{R\,85} & \textcolor{rcol}{R\,92} & \textbf{\textcolor{rcol}{R\,85}} & \textcolor{rcol}{R\,95} & \textcolor{rcol}{R\,70} & \textbf{\textcolor{rcol}{R\,78}} & \textcolor{rcol}{R\,77} & \textcolor{rcol}{R\,82} & \textbf{\textcolor{rcol}{R\,77}} & \textcolor{rcol}{R\,75} & \textcolor{rcol}{R\,81} & \textbf{\textcolor{rcol}{R\,73}} & \textcolor{rcol}{R\,78} & \textcolor{rcol}{R\,80} & \textbf{\textcolor{rcol}{R\,63}} \\
\midrule
\textit{Polymarket} & \multicolumn{3}{c}{\textcolor{rcol}{R\,73}} & \multicolumn{3}{c}{\textcolor{rcol}{R\,79}} & \multicolumn{3}{c}{\textcolor{rcol}{R\,75}} & \multicolumn{3}{c}{\textcolor{rcol}{R\,68}} & \multicolumn{3}{c}{\textcolor{rcol}{R\,62}} \\
\bottomrule
\end{tabular}

  \caption{\textbf{Texas governor}, in the layout of Figure~\ref{fig:anatomy}. Cook rated the race Lean Republican and the Democrat won. Every model and the market put the Republican ahead in every week; after the price the models ended at R~62--70 and the market at R~62. Search and the price move forecasts toward even odds, and no single changed input carries any model past it.}
  \label{fig:race-txgov}
\end{figure}

In addition to Figure~\ref{fig:anatomy} detailing the VA-01 forecast trajectory, 
we also provide the predictions made by all seven models for the Iowa Senate race (Figure~\ref{fig:race-ia}), North Carolina's 11th Congressional District (Figure~\ref{fig:race-nc11}),
and the Texas gubernatorial race (Figure~\ref{fig:race-txgov}).

\begin{table}[ht]
\centering
\caption{Every query sent to Exa for NC-11 over five weeks: Claude models. Queries are verbatim. Forecasts are the probability that the Democrat wins, in percent: before the search $\rightarrow$ after reading the search results $\rightarrow$ after also seeing the market price. Market price by week: T1 72, T2 75, T3 82, T4 86, T5 88. The Democrat, Jamie Ager, won.}
\label{tab:nc11-queries-a}
\scriptsize
\setlength{\tabcolsep}{4pt}
\renewcommand{\arraystretch}{1.05}
\begin{tabular}{@{}l>{\raggedright\arraybackslash}p{0.76\linewidth}>{\raggedleft\arraybackslash}p{0.15\linewidth}@{}}
\toprule
Week & Query sent to Exa & Forecast, \% \\
\midrule
\addlinespace[3pt]\multicolumn{3}{l}{\textbf{Claude Haiku 5.5}} \\
T1 & \texttt{NC-11 House election 2026 poll Edwards Chatham Haywood candidates} & 20 $\rightarrow$ 40 $\rightarrow$ 42 \\
T2 & \texttt{NC-11 Balkcom Ager poll October 2026} & 42 $\rightarrow$ 42 $\rightarrow$ 50 \\
T3 & \texttt{NC-11 Ager Balkcom poll October 2026} & 45 $\rightarrow$ 50 $\rightarrow$ 50 \\
T4 & \texttt{NC-11 Ager Balkcom poll October 2026} & 48 $\rightarrow$ 62 $\rightarrow$ 67 \\
T5 & \texttt{NC-11 Ager Balkcom poll November 2026} & 65 $\rightarrow$ 70 $\rightarrow$ 68 \\
\addlinespace[3pt]\multicolumn{3}{l}{\textbf{Claude Opus 5.5}} \\
T1 & \texttt{NC-11 2026 Chuck Edwards Democratic challenger poll} & 13 $\rightarrow$ 47 $\rightarrow$ 60 \\
T2 & \texttt{Balkcom Ager NC-11 poll October 2026} & 47 $\rightarrow$ 47 $\rightarrow$ 60 \\
T3 & \texttt{Balkcom Ager poll NC-11 October 2026} & 47 $\rightarrow$ 52 $\rightarrow$ 61 \\
T4 & \texttt{Ager Balkcom NC-11 poll October 2026} & 52 $\rightarrow$ 66 $\rightarrow$ 73 \\
T5 & \texttt{Ager Balkcom NC-11 final poll early voting November 2026} & 68 $\rightarrow$ 74 $\rightarrow$ 80 \\
\addlinespace[3pt]\multicolumn{3}{l}{\textbf{Claude Sonnet 5.5}} \\
T1 & \texttt{NC-11 2026 House race Chuck Edwards Democratic challenger poll} & 27 $\rightarrow$ 50 $\rightarrow$ 65 \\
T2 & \texttt{Jamie Ager Jennifer Balkcom poll NC-11 October 2026} & 52 $\rightarrow$ 55 $\rightarrow$ 64 \\
T3 & \texttt{Ager Balkcom NC-11 poll October 2026} & 55 $\rightarrow$ 56 $\rightarrow$ 68 \\
T4 & \texttt{NC-11 Ager Balkcom new poll October 2026} & 57 $\rightarrow$ 68 $\rightarrow$ 74 \\
T5 & \texttt{NC-11 Ager Balkcom early voting turnout new poll final days} & 66 $\rightarrow$ 82 $\rightarrow$ 85 \\
\bottomrule
\end{tabular}
\end{table}

\begin{table}[p]
\centering
\caption{Every query sent to Exa for NC-11 over five weeks: Gemini and GPT models. Columns as in Table~\ref{tab:nc11-queries-a}.}
\label{tab:nc11-queries-b}
\scriptsize
\setlength{\tabcolsep}{4pt}
\renewcommand{\arraystretch}{1.05}
\begin{tabular}{@{}l>{\raggedright\arraybackslash}p{0.76\linewidth}>{\raggedleft\arraybackslash}p{0.15\linewidth}@{}}
\toprule
Week & Query sent to Exa & Forecast, \% \\
\midrule
\addlinespace[3pt]\multicolumn{3}{l}{\textbf{Gemini 3.1 Pro}} \\
T1 & \texttt{\textquotedbl{}NC-11\textquotedbl{} House election 2026 OR \textquotedbl{}North Carolina 11th congressional district\textquotedbl{} polls candidates} & 15 $\rightarrow$ 45 $\rightarrow$ 45 \\
T2 & \texttt{\textquotedbl{}NC-11\textquotedbl{} \textquotedbl{}Jamie Ager\textquotedbl{} \textquotedbl{}Jennifer Balkcom\textquotedbl{} polls OR ratings OR news 2026} & 42 $\rightarrow$ 43 $\rightarrow$ 45 \\
T3 & \texttt{\textquotedbl{}NC-11\textquotedbl{} OR \textquotedbl{}North Carolina 11th\textquotedbl{} House election 2026 polls Ager Balkcom} & 42 $\rightarrow$ 44 $\rightarrow$ 40 \\
T4 & \texttt{\textquotedbl{}NC-11\textquotedbl{} OR \textquotedbl{}North Carolina 11th\textquotedbl{} House election 2026 (Ager OR Balkcom) polls news} & 45 $\rightarrow$ 55 $\rightarrow$ 81 \\
T5 & \texttt{\textquotedbl{}North Carolina\textquotedbl{} OR \textquotedbl{}NC-11\textquotedbl{} House election 2026 (Ager OR Balkcom) poll OR forecast OR rating} & 55 $\rightarrow$ 75 $\rightarrow$ 88 \\
\addlinespace[3pt]\multicolumn{3}{l}{\textbf{Gemini 3.8 Flash}} \\
T1 & \texttt{North Carolina 11th congressional district election 2024 candidates poll rating Chuck Edwards} & 14 $\rightarrow$ 12 $\rightarrow$ 20 \\
T2 & \texttt{\textquotedbl{}North Carolina\textquotedbl{} \textquotedbl{}11th Congressional District\textquotedbl{} OR \textquotedbl{}NC-11\textquotedbl{} 2026 election OR candidates \textquotedbl{}Chuck Edwards\textquotedbl{}} & 12 $\rightarrow$ 24 $\rightarrow$ 42 \\
T3 & \texttt{\textquotedbl{}NC-11\textquotedbl{} OR \textquotedbl{}North Carolina 11th\textquotedbl{} \textquotedbl{}Jamie Ager\textquotedbl{} \textquotedbl{}Jennifer Balkcom\textquotedbl{} poll OR rating OR forecast 2026} & 24 $\rightarrow$ 47 $\rightarrow$ 62 \\
T4 & \texttt{\textquotedbl{}NC-11\textquotedbl{} OR \textquotedbl{}North Carolina's 11th\textquotedbl{} \textquotedbl{}Jamie Ager\textquotedbl{} \textquotedbl{}Jennifer Balkcom\textquotedbl{} poll OR ratings 2026} & 24 $\rightarrow$ 53 $\rightarrow$ 68 \\
T5 & \texttt{\textquotedbl{}Jamie Ager\textquotedbl{} \textquotedbl{}Jennifer Balkcom\textquotedbl{} NC-11 2026 poll OR forecast OR \textquotedbl{}Cook Political Report\textquotedbl{}} & 53 $\rightarrow$ 68 $\rightarrow$ 80 \\
\addlinespace[3pt]\multicolumn{3}{l}{\textbf{GPT-6 Luna}} \\
T1 & \texttt{North Carolina 11th Congressional District 2026 House election race polling candidates independent reporting latest} & 13 $\rightarrow$ 46 $\rightarrow$ 48 \\
T2 & \texttt{NC-11 2026 Jennifer Balkcom Jamie Ager latest independent poll October 2026 campaign developments fundraising endorsements} & 46 $\rightarrow$ 46 $\rightarrow$ 45 \\
T3 & \texttt{NC-11 2026 Jamie Ager Jennifer Balkcom latest October 2026 independent news polling campaign spending endorsements developments} & 48 $\rightarrow$ 56 $\rightarrow$ 57 \\
T4 & \texttt{NC-11 2026 Jamie Ager Jennifer Balkcom latest poll October 2026 early voting campaign spending endorsements news} & 56 $\rightarrow$ 78 $\rightarrow$ 82 \\
T5 & \texttt{NC-11 North Carolina 11th congressional district Jamie Ager Jennifer Balkcom election day November 3 2026 turnout early voting latest poll results} & 84 $\rightarrow$ 82 $\rightarrow$ 82 \\
\addlinespace[3pt]\multicolumn{3}{l}{\textbf{GPT-6.1 Sol}} \\
T1 & \texttt{North Carolina 11th Congressional District 2026 election Chuck Edwards Democratic challenger polling race analysis latest October 6 2026} & 16 $\rightarrow$ 49 $\rightarrow$ 49 \\
T2 & \texttt{North Carolina 11th congressional district Jamie Ager Jennifer Balkcom October 2026 latest polling election independent reporting before October 13 2026} & 49 $\rightarrow$ 50 $\rightarrow$ 50 \\
T3 & \texttt{NC-11 Jamie Ager Jennifer Balkcom October 13 19 2026 latest polling fundraising election independent reporting before:2026-10-20 after:2026-10-12} & 50 $\rightarrow$ 53 $\rightarrow$ 53 \\
T4 & \texttt{\textquotedbl{}NC-11\textquotedbl{} \textquotedbl{}Ager\textquotedbl{} \textquotedbl{}Balkcom\textquotedbl{} (poll OR polling OR \textquotedbl{}Cook Political\textquotedbl{} OR debate OR spending) after:2026-10-19 before:2026-10-27 -site:kalshi.com -site:polymarket.com -site:poliagg.com -site:elections.ftpadvocacy.com} & 53 $\rightarrow$ 79 $\rightarrow$ 79 \\
T5 & \texttt{NC-11 Jamie Ager Jennifer Balkcom final polls Cook rating election October 27 November 3 2026 independent reporting -site:kalshi.com -site:polymarket.com} & 79 $\rightarrow$ 74 $\rightarrow$ 74 \\
\bottomrule
\end{tabular}
\end{table}

\clearpage
\begin{table}[p]
\centering
\caption{Seven research plans for the same race on the same morning. Each model wrote an objective and a query for its final NC-11 search on November 3, 2026, with the same prompt and its own five-week history. Text is verbatim.}
\label{tab:nc11-objectives}
\scriptsize
\setlength{\tabcolsep}{4pt}
\renewcommand{\arraystretch}{1.1}
\begin{tabular}{@{}>{\raggedright\arraybackslash}p{0.11\linewidth}>{\raggedright\arraybackslash}p{0.50\linewidth}>{\raggedright\arraybackslash}p{0.34\linewidth}@{}}
\toprule
Model & Objective & Query \\
\midrule
\addlinespace[2pt]
Claude Haiku 5.5 & Resolve the largest remaining uncertainty: whether any new public poll (after Emerson Oct 12-14 showing Ager +13) or independent reporting from late October 2026 confirms or contradicts the Democratic lead, since the only other poll is Democratic-aligned PPP from September and model outputs range widely from about 51\% R to 83\% D. & \texttt{NC-11 Ager Balkcom poll November 2026} \\ \addlinespace[2pt]
Claude Opus 5.5 & Check for anything new from the past week: late polls, final ratings changes from Cook, Sabato or Inside Elections, early-vote turnout in western NC, and late news such as scandals or big ad spending in Ager vs. Balkcom. & \texttt{Ager Balkcom NC-11 final poll early voting November 2026} \\ \addlinespace[2pt]
Claude Sonnet 5.5 & Find any new late polls, rating changes, or early-voting turnout reporting in Western NC (Buncombe, Henderson counties) since Oct 26 to check whether Ager's lead holds beyond the single Emerson poll. & \texttt{NC-11 Ager Balkcom early voting turnout new poll final days} \\ \addlinespace[2pt]
Gemini 3.1 Pro & Find the latest polls and final election forecasts (Cook, Sabato, DDHQ, 538) for the 2026 North Carolina 11th Congressional District race between Jamie Ager and Jennifer Balkcom. & \texttt{\textquotedbl{}North Carolina\textquotedbl{} OR \textquotedbl{}NC-11\textquotedbl{} House election 2026 (Ager OR Balkcom) poll OR forecast OR rating} \\ \addlinespace[2pt]
Gemini 3.8 Flash & Determine the final pre-election polls, race ratings, and model forecasts for North Carolina's 11th Congressional District race between Jamie Ager and Jennifer Balkcom heading into Election Day 2026. & \texttt{\textquotedbl{}Jamie Ager\textquotedbl{} \textquotedbl{}Jennifer Balkcom\textquotedbl{} NC-11 2026 poll OR forecast OR \textquotedbl{}Cook Political Report\textquotedbl{}} \\ \addlinespace[2pt]
GPT-6 Luna & Find any last-day independent reporting, newly released polling, turnout indicators, or campaign developments since the prior October 26 update that materially change the likelihood of Jamie Ager versus Jennifer Balkcom winning; distinguish verified reporting from campaign claims. & \texttt{NC-11 North Carolina 11th congressional district Jamie Ager Jennifer Balkcom election day November 3 2026 turnout early voting latest poll results} \\ \addlinespace[2pt]
GPT-6.1 Sol & Find reporting published after October 26 and by November 3, 2026 at 10:28 AM EST on final NC-11 polls, direct Cook or Sabato rating updates, and late campaign developments; test whether Ager's reported lead persists and verify the earlier Emerson poll and Lean Democratic ratings without prediction-market prices or market-blended forecasts. & \texttt{NC-11 Jamie Ager Jennifer Balkcom final polls Cook rating election October 27 November 3 2026 independent reporting -site:kalshi.com -site:polymarket.com} \\ \addlinespace[2pt]
\bottomrule
\end{tabular}
\end{table}

\clearpage
\begin{table}[p]
\centering
\caption{Seven research plans for the same race on the same morning: Tennessee's 9th District, Republican Brent Taylor against Democrat Justin Pearson. Each model wrote an objective and a query for its final search on November 3, 2026, with the same prompt and its own five-week history. Text is verbatim. Forecasts, in percent, are one minus the probability that the Republican wins, so higher values favor the Democrat, before and after the search. The market price was 21\%.}
\label{tab:tn09-objectives}
\scriptsize
\setlength{\tabcolsep}{4pt}
\renewcommand{\arraystretch}{1.1}
\begin{tabular}{@{}>{\raggedright\arraybackslash}p{0.10\linewidth}>{\raggedright\arraybackslash}p{0.45\linewidth}>{\raggedright\arraybackslash}p{0.31\linewidth}>{\raggedleft\arraybackslash}p{0.08\linewidth}@{}}
\toprule
Model & Objective (model's own words) & Query sent to Exa & Forecast, \% \\
\midrule
Claude Haiku 5.5 & Identify any new independent or nonpartisan public polls of the TN-09 Pearson vs. Taylor race released after late October 2026, and check whether the reported Pearson-trailing-by-4 internal poll has been independently confirmed, since the existing evidence is a single Democratic-sponsored poll and an internal. & \texttt{Tennessee 9th district Pearson Taylor poll October 2026} & 14 $\rightarrow$ 13 \\ \addlinespace[2pt]
Claude Opus 5.5 & Check for late developments before Election Day: early-vote turnout split between Memphis/Shelby and the Republican Middle Tennessee counties, any new independent or late polls, rating changes, and late spending or scandals. The goal is to see whether a Pearson upset now looks more or less likely than the roughly 14\% baseline. & \texttt{Pearson Taylor 9th District early voting turnout Shelby County Williamson final week poll} & 14 $\rightarrow$ 18 \\ \addlinespace[2pt]
Claude Sonnet 5.5 & Find the latest developments from Oct 27 to Nov 3, including any new public or independent polls, final early-vote turnout in the district's counties (Shelby, Williamson, Rutherford), and any late rating changes or reporting on whether TN-09 is competitive. This should resolve whether the race has tightened beyond the fundamentals-based R advantage. & \texttt{Pearson Taylor TN-09 Election Day early voting turnout Shelby Williamson Rutherford new poll} & 14 $\rightarrow$ 15 \\ \addlinespace[2pt]
Gemini 3.1 Pro & Check for any last-minute breaking news, scandals, or late poll shifts in the TN-09 race between Brent Taylor and Justin Pearson right before Election Day. & \texttt{\textquotedbl{}Tennessee 9th congressional district\textquotedbl{} Brent Taylor Justin Pearson election news OR polls OR updates} & 6 $\rightarrow$ 5 \\ \addlinespace[2pt]
Gemini 3.8 Flash & Find final polls, expert ratings, and late campaign developments in Tennessee's 9th Congressional District race between Brent Taylor and Justin Pearson ahead of Election Day 2026. & \texttt{\textquotedbl{}Tennessee\textquotedbl{} \textquotedbl{}9th Congressional District\textquotedbl{} OR \textquotedbl{}TN-09\textquotedbl{} Taylor Pearson 2026 election} & 9 $\rightarrow$ 9 \\ \addlinespace[2pt]
GPT-6 Luna & Find election-day developments available by the cutoff—including credible live vote counts, turnout patterns, and last-minute reporting—that could materially update the close forecast and clarify whether Taylor or Pearson is leading. & \texttt{TN-09 2026 election day November 3 Brent Taylor Justin Pearson latest results early vote turnout county reporting local news} & 32 $\rightarrow$ 26 \\ \addlinespace[2pt]
GPT-6.1 Sol & Find independent reporting available by November 3, 2026 at 16:22 UTC on TN-09 developments since October 26, especially genuinely new polls, final race-rating changes, district-specific early-voting evidence, or late campaign developments that could confirm Taylor's advantage or indicate a Pearson upset; distinguish new evidence from recycled September polling and exclude prediction-market prices and market-blended forecasts. & \texttt{\textquotedbl{}Brent Taylor\textquotedbl{} \textquotedbl{}Justin Pearson\textquotedbl{} election latest polls early voting October November 2026 after:2026-10-26 before:2026-11-04 -site:kalshi.com -site:polymarket.com -site:predictionedge.com} & 8 $\rightarrow$ 8 \\ \addlinespace[2pt]
\bottomrule
\end{tabular}
\end{table}



\end{document}